%% file: main.tex
\documentclass[10pt]{article}
\usepackage[preprint]{tmlr}
\input{math_commands.tex}

\usepackage{amsmath,amssymb,booktabs,graphicx,listings}
\usepackage{hyperref}
\usepackage{url}
\usepackage{xcolor}
\title{Calibrated uncertainty for AI agents on a re-implemented qubit system-identification benchmark: a conformal study}
\author{\name Vishwaksena V. Dingari \email vishwaksena.dingari@gmail.com \\
      \addr Independent Researcher
      \AND
      \name Nagendar Gouru \email nagendar@gmail.com \\
      \addr Independent Researcher
      \AND
      \name Sai Praveen Chettupalli \email saichettupalli@gmail.com \\
      \addr Independent Researcher
      \AND
      \name Narahara Chari Dingari\thanks{Corresponding author.} \email ndingari@wpi.edu \\
      \addr Department of Data Science, Unity Hall 3rd Floor Room 366,\\
      27 Boynton St, Worcester MA 01609\\
      Worcester Polytechnic Institute\\
      \addr SciEncephalon Corp., 12724 Gran Bay Pkwy W Suite 410,\\
      Jacksonville FL 32258-9486}
\def\month{MM}
\def\year{YYYY}
\def\openreview{\url{https://openreview.net/forum?id=XXXX}}
\begin{document}
\maketitle
\begin{abstract}
\input{abstract_v7.tex}
\end{abstract}
\input{intro_v8.tex}
\input{setting_v7.tex}
\input{results_main_v8.tex}
\input{discussion_v8.tex}
\makeatletter
\if@accepted
\input{declarations_v9_arxiv.tex}
\fi
\makeatother
\bibliographystyle{tmlr}
\bibliography{refs}
\appendix
\input{appx_new_v7.tex}

\input{secA_app_v8.tex}
\input{methods_v8app.tex}
\input{results_app_v7.tex}
\input{appendix.tex}
\clearpage
\input{appx_scope_v8.tex}
\end{document}

%% file: math_commands.tex
\usepackage{amsmath,amsfonts,bm}

\def\eqref#1{equation~\ref{#1}}

\def\1{\bm{1}}

\DeclareMathAlphabet{\mathsfit}{\encodingdefault}{\sfdefault}{m}{sl}
\SetMathAlphabet{\mathsfit}{bold}{\encodingdefault}{\sfdefault}{bx}{n}



%% file: abstract_v7.tex
Agents that fit models to simulated quantum experiments give error bars that miss far more often than claimed, and the standard conformal fix restores the average while hiding large gaps between groups. We show this on QLB-mini, a single-qubit system-identification task in the style of Quantum Lab Bench. It is our own re-implementation, not the original benchmark. An agent sees noisy counts and predicts outcome probabilities, each with a 90\% interval, at 12 held-out settings. Its own intervals cover 0.569 of the true values in-distribution and 0.163 on a harder card family. Split conformal calibration brings the average to 0.894, but coverage is 1.000 on one card family and 0.756 on another, and only 0.529 and 0.732 under two of our four shifts. Learned local scales and conformalized quantile regression give narrower intervals, then lose coverage under shift. Among the methods we tested, only labelled data from the shifted condition, used for matched recalibration or adaptive conformal inference, brings coverage back near 0.90, and it costs width. Language-model agents fare worse: with a prompt that does not name the hidden effects, their own intervals cover 0.28 to 0.71, and after calibration the intervals are almost as wide as a constant predictor's. Benchmarks for agents should report coverage by subgroup and under shift.

%% file: intro_v8.tex
\section{Introduction}
\label{sec:intro}

Agent benchmarks score what an agent predicts, but not whether the agent knows how wrong the prediction is. Language-model agents are now tested on work that resembles a laboratory. They choose measurements, fit models to noisy data and predict how a physical system responds to inputs they have not seen. Quantum Lab Bench \citep{malinowski2026qlb,malinowski2026blog} poses such tasks as simulated quantum experiments with hidden physics and grades point predictions and controls by fidelity.

A point score on one new setting cannot tell an experimenter when to trust that prediction, particularly when the model class is wrong. A fitted qubit model can reproduce its calibration data and still fail at a new setting, because its model class omits an effect such as a delayed control line, slow frequency noise or leakage out of the qubit. A prediction interval that covers the truth at its stated rate is then an experimenter's main warning. Quantum Lab Bench does not score uncertainty.

We test interval coverage on QLB-mini, a single-qubit system-identification task that we built in the style of Quantum Lab Bench and cross-checked against its three public example cards. An agent sees noisy counts from a fixed battery of experiments and predicts outcome probabilities, each with a 90\% interval, at 12 held-out settings. We compare the intervals that agents report for themselves with split conformal intervals \citep{vovk2005,papadopoulos2002,lei2018} and with five extensions: group-conditional calibration, learned local scales, conformalized quantile regression \citep{romano2019}, adaptive conformal inference \citep{gibbs2021} and the hierarchical procedures of \citet{dunn2023twolayer}. We evaluate them in-distribution and under four shifts that never enter calibration: fewer shots, a harder card family, an effect outside every fitted model class and leakage into a third level. The leakage family is motivated by public card 41. Its parameterisation is ours, and none of the fitted model classes contains it.

The agents' own intervals miss far more often than claimed. A least-squares agent's 90\% intervals cover 0.569 of targets in-distribution and 0.163 on the harder family. The cause is misspecification: the intervals describe the scatter of a fit under the assumed model, not its bias.

Conformal calibration restores the average and hides the groups. Pooled split conformal intervals cover 0.894 in-distribution, made of 1.000 on the family where the nominal model is correct and 0.756 on the family with a delayed control line.

Fixes that use only in-distribution data fail under shift. Learned local scales and conformalized quantile regression give narrower intervals in-distribution and then lose coverage under fewer shots, the effect outside the model classes and leakage. Matched recalibration and adaptive conformal inference bring coverage back near 0.90, but both need labels from the shifted condition. On the harder family the recalibrated intervals are 0.62 to 0.63 times as wide as those of a constant predictor.

Language-model agents are overconfident too. With the no-hint prompt, their own intervals cover 0.28 to 0.71 in-distribution. After calibration, the intervals of the agents that answer directly are nearly as wide as a constant predictor's. A stronger model, Opus~5.5, narrows them only to 0.74 against 0.91. For the agents that answer directly and for the Haiku code agent, removing the names of the hidden effects from the prompt changed none of these results.

Our contributions are:
\begin{itemize}
\item QLB-mini, a single-qubit task with six card families, three of them used only as shifts, cross-checked against the public example cards of Quantum Lab Bench, with code and data in the anonymized archive in supplementary material.
\item A coverage evaluation of the intervals that agents report for themselves, for least-squares agents and for language-model agents, with two prompt versions, a uniform repair protocol and reported failure counts.
\item A comparison of conformal methods under the same agent and data: pooled and episode-level split conformal, group-conditional calibration, learned scales, conformalized quantile regression, adaptive conformal inference and hierarchical subsampling, with their guarantees stated.
\item Evidence that marginal coverage hides group gaps and that, among the methods tested, recovery under shift needed labelled shifted data, with widths judged against a constant predictor.
\end{itemize}

Section~\ref{sec:related} reviews related work, Sec.~\ref{sec:setting_main} describes QLB-mini, Sec.~\ref{sec:methods_main} the agents and methods, and Sec.~\ref{sec:results_main} the results. Section~\ref{sec:discussion_main} discusses them and states the limitations.

\section{Related work}
\label{sec:related}

\paragraph{Quantum Lab Bench.}
Quantum Lab Bench \citep{malinowski2026qlb,malinowski2026blog} evaluates AI agents on system identification and control in simulated quantum experiments with white-box and gray-box cards, on the Inspect AI harness \citep{inspectai}. After a learning phase with a budget of shots and tool actions, the agent submits a control waveform and a predictor for unseen settings, scored by fidelity thresholds. Three gray-box example cards are public. Only point predictions are scored.

\paragraph{Hamiltonian learning and noise characterisation.}
\citet{wiebe2014} learned and certified Hamiltonians with quantum resources, and \citet{granade2012} developed online Bayesian Hamiltonian learning. \citet{bylander2011} measured the noise spectrum of a flux qubit, and \citet{kelly2014} optimised gates on hardware. Bayesian methods quantify uncertainty within an assumed model class. We ask whether intervals cover the truth when the class is wrong.

\paragraph{Conformal prediction.}
Conformal prediction \citep{vovk2005} gives finite-sample marginal coverage under exchangeability, and its Mondrian form gives coverage within fixed groups. \citet{papadopoulos2002} introduced the split form for regression, \citet{lei2018} analysed it and \citet{angelopoulos2021} give a tutorial. Conformalized quantile regression \citep{romano2019} adapts the width to the input. Weighted conformal prediction \citep{tibshirani2019} handles covariate shift with likelihood-ratio weights, \citet{barber2023} bound the coverage loss without exchangeability, and adaptive conformal inference \citep{gibbs2021} updates the miscoverage level online. \citet{dunn2023twolayer} treat two-layer data in which groups are exchangeable, which matches our episodes of 12 queries. We run all of these except the method of \citet{barber2023}.

\paragraph{Uncertainty in language models.}
\citet{kadavath2022} found large language models often well calibrated when judging their own answers, \citet{xiong2024} found verbalised confidence overconfident, and \citet{quach2024} applied conformal prediction to text generation. These works concern text; we study numerical intervals for physical quantities.

%% file: setting_v7.tex
\section{Setting}
\label{sec:setting_main}

QLB-mini is a single-qubit system-identification task written for this study with AI assistance (Appendix~\ref{sec:aitools}). It follows the public description of Quantum Lab Bench \citep{malinowski2026blog} and the nominal model and parameter priors of its example card 41 \citep{malinowski2026qlb}. QLB-mini is a re-implementation, not the original benchmark: it has no control tasks, fidelity scoring, multi-qubit cards or tool interaction. The simulator, agents, seeds, episodes and raw agent outputs are in the anonymized archive in supplementary material (\texttt{supplementary\_code\_and\_data/}). Appendix~\ref{sec:setting} gives the full definition.

\paragraph{Device and queries.}
Each card is a qubit with Hamiltonian
\begin{equation}
H(t) = \tfrac{1}{2}\big[(\delta + \xi(t))\,Z + g_x\, u(t-\tau)\,X + g_y\, v(t-\tau)\,Y\big],
\label{eq:ham7}
\end{equation}
with static detuning $\delta \sim U(-0.25, 0.25)$, control gains $g_x, g_y \sim U(0.85, 1.15)$, control waveforms $u, v \in [-1,1]$, a control-line delay $\tau \ge 0$ and detuning noise $\xi(t)$, an Ornstein--Uhlenbeck process \citep{uhlenbeck1930} with standard deviation $\sigma$ and correlation time $\tau_c$. With $\tau = 0$ and $\xi = 0$ this is the nominal model of card 41. A setting fixes a preparation in $\{|0\rangle, |1\rangle, |+\rangle, |{+i}\rangle\}$, a control waveform and a measurement basis in $\{X, Y, Z\}$. An episode consists of one card, the counts from a fixed battery of 37 Rabi, Ramsey and quadrature settings, each measured with $n = 100$ shots ($n = 20$ in the fewer-shots conditions), and 12 random held-out queries of Rabi, Ramsey and smooth-envelope type. The target of each query is the reference probability $P(+)$ of the $+1$ outcome, not a shot-noise estimate. For the noisy families C and D it averages 2000 noise trajectories, with Monte Carlo standard error at most 0.011.

\paragraph{Card families.}
\begin{itemize}
\item[A] Nominal: $\tau = 0$, $\xi = 0$. The nominal model is correct.
\item[B] Delayed control line: $\tau \sim U(0.2, 0.8)$.
\item[C] Detuning noise: $\sigma \sim U(0.05, 0.15)$, $\tau_c \sim U(2, 10)$.
\item[D] Harder: delay $\tau \sim U(0.3, 1.0)$ with strong noise, $\sigma \sim U(0.12, 0.25)$.
\item[E] Outside the fitted classes: a drive-dependent detuning $\delta + \chi(u^2+v^2)$ with $\chi \in [0.10, 0.30]$ and a cubic drive $u - \kappa u^3$ with $\kappa \in [0.05, 0.15]$, without delay or noise.
\item[F] Leakage into a third level, motivated by public card 41: the drive couples $|1\rangle$ to $|2\rangle$, with anharmonicity $\alpha \sim -U(1.0, 2.5)$, and population in $|2\rangle$ is read out as the $-$ outcome. The parameterisation is ours, none of the fitted model classes contains it, and the agents and methods were fixed before family F existed (Appendix~\ref{app:familyF}).
\end{itemize}

\paragraph{Calibration, test and shift conditions.}
The calibration set has 300 episodes drawn equally from families A--C at $n = 100$. Each test condition has 300 episodes: in-distribution (A--C, $n = 100$), fewer shots (A--C, $n = 20$), family D at $n = 100$ and at $n = 20$, and families E and F at $n = 100$. Families D, E and F appear only as shifts. Each shifted condition has a matched recalibration set of 100 labelled episodes. For family D at both shot counts and for family E, 1000-episode pools allow repeated recalibration draws. The language-model agents are run on 40 calibration episodes and on 40 test episodes in each of the in-distribution, fewer-shots and family-D conditions.

\paragraph{Cross-check with the public cards.}
QLB-mini agrees with the public information on the single-qubit card and differs in two small points that we report. We compared it with the public example cards 16, 41 and 42 and the public protocol file \citep{malinowski2026qlb} (Appendix~\ref{app:xcheck}, Table~\ref{tab:xcheck}). The nominal Hamiltonian, the parameter priors, the preparations, the measurement bases, the control knobs, the 100 shots per setting and the query types match card 41. Cards 16 and 42 describe two- and three-qubit devices, which QLB-mini does not cover. On 80 public predictor-check settings that lie on QLB-mini's time grid, QLB-mini's propagator matches exact propagation to within $1.48\times 10^{-4}$. The first discrepancy concerns our reference targets: for 360 family-A queries they differ from exact matrix-exponential propagation by 0.0015 on average and by at most 0.011, small against the half-widths of 0.08 or more of the conformal intervals studied here. The second concerns waveform length: 7 of 2940 waveforms (0.24\%), all Ramsey queries, are longer than the card cap of 16 time units, with a maximum of 16.88.

\section{Agents and uncertainty methods}
\label{sec:methods_main}

Each agent receives the battery counts of one episode and returns, for each query $j$, a point prediction $\hat p_j$ of $P(+)$ and its own 90\% interval. Appendix~\ref{sec:methods} gives the full definitions.

\paragraph{Least-squares agents.}
LS-nominal fits $\theta = (\delta, g_x, g_y)$ of the nominal model by weighted least squares, with inverse binomial-variance weights and several starting points, and predicts $\hat p_j = p_j(\hat\theta)$. LS-ensemble fits three model classes in the same way and predicts their mean: $M_0$ is the nominal model, $M_1$ adds the delay, and $M_2$ adds the delay and quasi-static Gaussian detuning noise. $M_2$ contains the effect types of family D apart from the finite correlation time. No class contains the effects of families E or F.

\paragraph{Language-model agents.}
In the direct mode a model has no tools and returns, as JSON, a prediction and a 90\% interval per query. We ran Claude Haiku~5.5, GPT-5.4 mini, DeepSeek-chat and Opus~5.5 (\texttt{claude-opus-5-5}, adaptive thinking at low effort). In the code mode a model writes one Python script that fits the data with NumPy and SciPy and runs in a sandbox with an import allowlist and a CPU-time limit; we ran Haiku~5.5, GPT-5.4 mini and DeepSeek-chat with the earlier prompt and Haiku~5.5 with the new prompt. The earlier prompts named the delay and fluctuating-detuning effects. The new prompt replaces this with the discrepancy sentence of the public cards, and we report both versions. All new runs follow one protocol: one attempt, then at most one repair attempt that repeats the prompt and states why the reply was unusable; failures after the repair stay failures (Appendix~\ref{app:nohint}; prompts in Appendix~\ref{app:prompts}).

\paragraph{Own intervals.}
For the least-squares agents, the delta method gives $\hat p_j \pm z_{0.95}\, s^{\Delta}_j$ with $s^{\Delta}_j = (g_j^\top \hat\Sigma g_j)^{1/2}$, where $g_j$ is the gradient of $p_j$ at $\hat\theta$ and $\hat\Sigma$ the weighted least-squares covariance; the scale is floored at 0.005. The parametric bootstrap refits replicate data sets ($B = 30$, or $B = 200$ where stated) and gives the bootstrap-normal interval $\hat p_j \pm z_{0.95}\, s^{\mathrm{boot}}_j$. For LS-ensemble, the spread $s^{\mathrm{ens}}_j$ of the three class predictions gives $\hat p_j \pm z_{0.95}\, s^{\mathrm{ens}}_j$. For language-model agents, the own interval is the one they report.

\paragraph{Split conformal prediction.}
A calibration set of $K$ episodes gives $N = 12K$ normalised scores $R_i = |y_i - \hat p_i|/s_i$, where $y_i$ is the reference $P(+)$ and $s_i$ a scale. The interval is $\hat p \pm \hat q\, s$ with
\begin{equation}
\hat q = R_{(\lceil (N+1)(1-\alpha) \rceil)}.
\label{eq:quantile7}
\end{equation}
We use $s = \max(s^{\mathrm{boot}}, 0.005)$ unless stated, $s = 1$ for the constant score and half the own width for language-model agents. The episode-level variant uses one score per episode, $E_k = \max_{j} |y_{kj} - \hat p_{kj}|/s_{kj}$, with $N$ replaced by $K$. The Mondrian variant computes $\hat q$ within groups: the true card family, an oracle that an experimenter does not have, or a label-free taxon given by the terciles of the log chi-square of the nominal fit, with cut points fixed on the calibration set. Matched recalibration recomputes $\hat q$ on 100 labelled episodes from the shifted condition.

\paragraph{Further conformal methods.}
All use the same agent and the same 300 calibration episodes. The learned-scale method (LW-learned, locally weighted split conformal prediction with an estimated scale function; \citealp{lei2018}) regresses $\log|y - \hat p|$ linearly on $\hat p$, the logarithms of $s^{\mathrm{boot}}$, $s^{\mathrm{ens}}$ and $s^{\Delta}$ and the log chi-square of the nominal fit; it trains on 150 episodes and calibrates on the other 150, averaged over 20 random splits. Conformalized quantile regression (CQR; \citealp{romano2019}) fits linear quantile regressions at levels 0.05 and 0.95 on the same features and splits. Adaptive conformal inference (ACI; \citealp{gibbs2021}) runs online over the test episodes in order. After episode $t$ the reference labels are revealed and
\begin{equation}
\alpha_{t+1} = \alpha_t + \gamma\,(\alpha - \mathrm{err}_t),
\label{eq:aci7}
\end{equation}
where $\alpha_1 = 0.1$ and $\mathrm{err}_t \in [0,1]$ is the fraction of the 12 queries of episode $t$ that the interval misses; test episodes are processed in their generation order. The threshold is the $1-\alpha_t$ quantile of the fixed calibration scores, the interval is $[0,1]$ when $\alpha_t \le 0$ and the point prediction when $\alpha_t \ge 1$, and $\alpha_t$ is not otherwise clipped. We report $\gamma = 0.02$ and give $\gamma = 0.005$ and $0.05$ for the stream. For \citet{dunn2023twolayer} we run single subsampling (one random score per calibration episode, 300 scores) and repeated subsampling (200 subsamples, averaged conformal p-values), the latter at $\alpha$ and at $\alpha/2$. Their pooled-CDF method equals pooled split conformal here, because every episode has 12 queries. Weighted conformal prediction with estimated weights is described in Sec.~\ref{sec:wcp}. As a width reference, a constant predictor equal to the mean calibration outcome is calibrated by split conformal prediction on its absolute residuals.

\paragraph{What the guarantees cover.}
The exchangeable unit is the episode. Under episode exchangeability, the episode-level method covers all 12 queries of an episode with probability at least $1-\alpha$ in finite samples, and so does its Mondrian version within a fixed, known group. The pooled scores of one episode are dependent, so pooled-query coverage is an empirical property; the same holds for the taxon, whose cut points are estimated. LW-learned and CQR are valid for a calibration query exchangeable with the test query. Queries within an episode are dependent, so, as for pooled split conformal, their query-level coverage is an empirical property. Neither protects under shift. Single subsampling guarantees at least $1-\alpha$ for a random query of a new episode, and repeated subsampling at least $1-2\alpha$. Matched recalibration needs labelled data from the shifted condition. ACI needs labels after every episode, and its guarantee is long-run: the average miss rate lies within $(\max(\alpha_1, 1-\alpha_1)+\gamma)/(\gamma T)$ of $\alpha$ for any sequence, which is 0.15 for $T = 300$ episodes and $\gamma = 0.02$. No method calibrated in-distribution has a guarantee under shift. Table~\ref{tab:guar} summarises the earlier methods.

\paragraph{Metrics.}
Per-query coverage is the fraction of test queries whose reference $P(+)$ lies in the interval. All-query coverage (allq) is the fraction of test episodes with all 12 queries covered. Width is the mean interval length after clipping to $[0,1]$. Confidence intervals come from bootstrap resampling of test episodes and reflect test sampling only. Variability from the calibration set is studied separately, by repeated matched-recalibration draws (Table~\ref{tab:draws}) and a calibration-size sweep (Sec.~\ref{sec:res_calsize}); the language-model intervals are conditional on their 40 calibration episodes.

%% file: results_main_v8.tex
\section{Results}
\label{sec:results_main}

All coverages are per-query coverages of the reference $P(+)$ at a 90\% target, with episode-bootstrap 95\% confidence intervals in brackets. Least-squares results use 300 test episodes per condition and concern LS-nominal unless stated. Language-model results use 40 test episodes per condition. Table~\ref{tab:methods} lists every method in every condition for LS-nominal.

\subsection{Agents' own intervals miss far more often than claimed}
\label{sec:res7_own}

\begin{figure}[t]
\centering
\includegraphics[width=\linewidth]{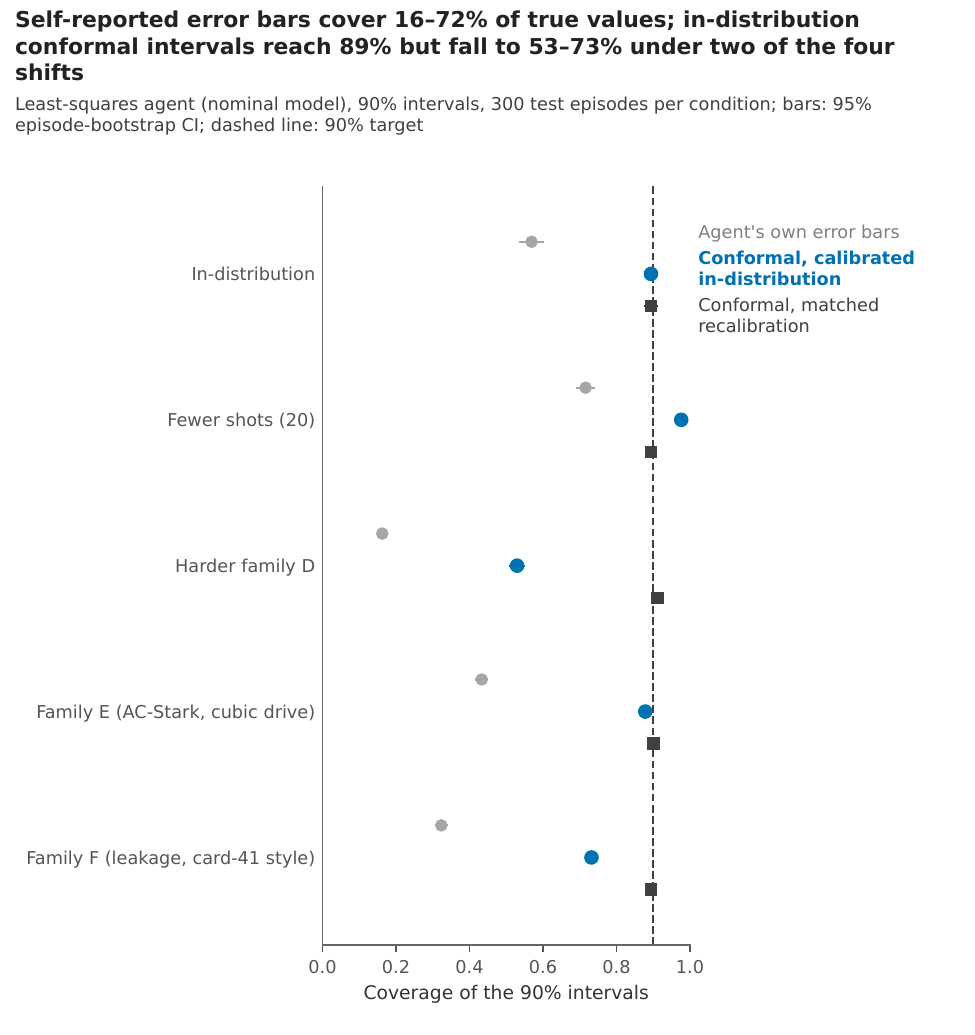}
\caption{The agent's own 90\% intervals miss far more often than claimed in every condition; pooled conformal calibration repairs only the in-distribution case, and matched recalibration repairs the shifts. Per-query coverage of LS-nominal under six test conditions (300 test episodes each) for the own delta-method interval, the bootstrap-normal interval, pooled split conformal calibrated on 300 in-distribution episodes, and recalibration on 100 matched episodes from the test condition. Dashed line: 90\% target.}
\label{fig:headline}
\end{figure}

The least-squares agent's own 90\% intervals cover 0.569 of targets in-distribution and fall further under every hard shift (Figure~\ref{fig:headline}). The delta-method interval covers 0.569 $[0.535,0.604]$ at width 0.045, and the bootstrap-normal interval 0.557 $[0.522,0.593]$. On family D the delta method covers 0.163 $[0.151,0.175]$, on family E 0.433 and on family F 0.323 $[0.306,0.341]$. With fewer shots coverage rises to 0.716 at width 0.102, because the statistical error grows relative to the fixed bias. The scale floor of 0.005 does not cause the gap: without it, in-distribution coverage is 0.547.

The cause is misspecification. The delta method and the bootstrap describe the scatter of a fit under the assumed model, not its bias. By family, delta-method coverage is 0.88 on family A, where the nominal model is correct, 0.54 on C and 0.28 on B (Table~\ref{tab:fam}). The pattern holds at other levels, with 0.49 at 80\% and 0.62 at 95\% (Table~\ref{tab:levels}). The ensemble spread of LS-ensemble, a different own interval, covers 0.69 in-distribution (Table~\ref{tab:ls}).

\subsection{Conformal intervals repair the in-distribution case and fail under hard shifts}
\label{sec:res7_cp}

Pooled split conformal calibration brings in-distribution coverage to the target. With the bootstrap scale it covers 0.894 $[0.876,0.912]$ at width 0.174. This coverage is empirical, because the 12 scores of an episode are dependent. The episode-level method, which carries the finite-sample guarantee, covers all 12 queries in 0.87 of in-distribution episodes, at per-query coverage 0.99 and width 0.42. Over 400 random splits of the pooled calibration and test episodes its mean allq is 0.9025, against the exact expectation of 0.9003 (Sec.~\ref{sec:res_eplevel}).

With fewer shots the pooled intervals pay in width. They over-cover at 0.976 with width 0.360, because the scale grows with the shot noise while the quantile was set on 100-shot data, where bias dominated. A matched 20-shot set gives 0.894 at width 0.191.

Under the hard shifts the calibrated intervals fail. Calibrated in-distribution, they cover 0.529 $[0.508,0.550]$ on family D and 0.732 $[0.714,0.751]$ on family F (Figure~\ref{fig:headline}). On family E they cover 0.878 $[0.866,0.890]$, an interval that excludes 0.90. On family D at 20 shots the two shifts partly offset, at 0.808. When the family-E effect is scaled from $\times 0.5$ to $\times 4$, in-distribution-calibrated coverage falls from 0.975 to 0.427 (Table~\ref{tab:graded}). The episode-level method fails as well: on family D its allq falls to 0.22.

Matched recalibration brings coverage to between 0.875 and 0.912 under every shift, at the price of width. The 0.875 on family D at 20 shots lies below the target, and its interval $[0.863,0.887]$ excludes 0.90. On one 100-episode set per condition it gives 0.912 at width 0.541 on family D, 0.894 at width 0.345 on family F, 0.900 at width 0.195 on family E and 0.875 at width 0.465 on family D at 20 shots. Over 200 draws of 100 matched episodes from 1000-episode pools, each tested on the remaining pool episodes, mean coverage is 0.899, 0.900 and 0.900 for family D at 100 and 20 shots and family E, and single draws lie between 0.876 and 0.919 (5th to 95th percentiles; Table~\ref{tab:draws}). On family D these intervals are 0.62 to 0.63 times as wide as those of a constant predictor, against 0.19 in-distribution (Table~\ref{tab:const}). They are barely narrower than intervals around a constant predictor, so they say little about $P(+)$: the nominal model cannot represent family D.

\subsection{Marginal coverage hides group gaps}
\label{sec:res7_groups}

\begin{figure}[t]
\centering
\includegraphics[width=\linewidth]{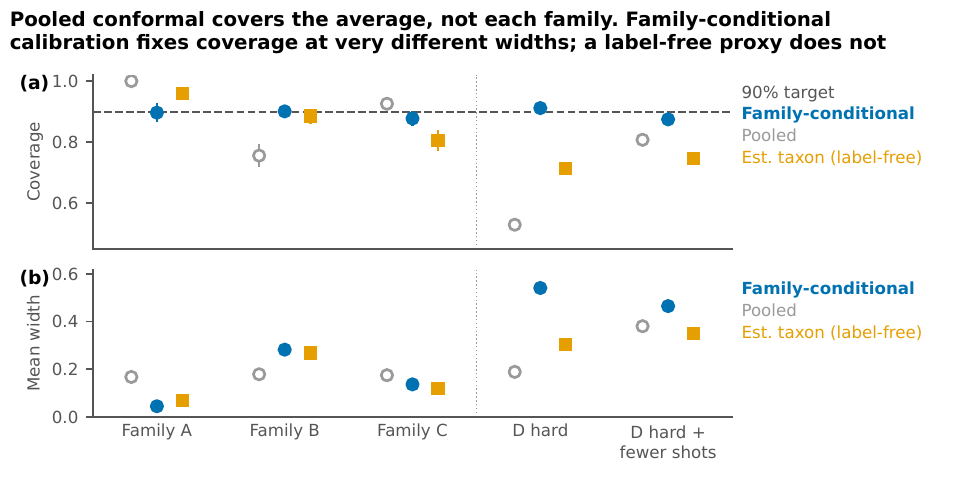}
\caption{Family-conditional calibration evens out coverage across families by letting the width vary; the estimated taxon helps on family B but not on family D. LS-nominal, pooled-query conformal with bootstrap scale ($B=200$), 90\% target. (a)~Coverage and (b)~mean width by family for pooled, family-conditional (Mondrian, true label) and estimated-taxon calibration. A--C: in-distribution, 100 test episodes each; D at 100 and 20 shots: 300 test episodes each. For D the family-conditional bars show matched recalibration on one labelled 100-episode family-D set; for A--C they are an oracle with the true label. Dashed line: 90\% target.}
\label{fig:family}
\end{figure}

The in-distribution 0.894 averages very different families (Figure~\ref{fig:family}, Table~\ref{tab:family}). Pooled intervals cover 1.000 on family A, 0.756 $[0.719,0.792]$ on B and 0.926 on C, at nearly equal widths of 0.168 to 0.179. They are too wide where the nominal model is right and too narrow where it omits the delay.

Calibration within each family evens out coverage by moving width between families. With the true family label, an oracle, and about 100 calibration episodes per family, coverage is 0.897, 0.901 and 0.878, at widths of 0.045 on A, 0.282 on B and 0.137 on C, a factor of six between A and B. Under episode exchangeability within a known family, the episode-level version of this method has a finite-sample guarantee per family. Known labels do not cover the shot shift: with a 20-shot calibration set of about 33 episodes per family, coverage is 0.847 on family A.

A label-free group does not replace the label. The taxon built from the fit quality of the nominal model gives 0.958, 0.886 and 0.805 on A, B and C. It repairs family B and degrades family C. All family-D episodes fall in its top tercile, whose quantile is set mostly by family-B episodes, and coverage there is 0.714 $[0.696,0.732]$. On family D at 20 shots the taxon gives 0.746, below the 0.808 of pooled calibration. Setting the cut points on a separate half of the calibration set changes coverage by at most 0.016 (Sec.~\ref{sec:res_family}).

\subsection{Only labelled data from the shifted condition brings coverage back}
\label{sec:res7_methods}

\begin{figure}[t]
\centering
\includegraphics[width=\linewidth]{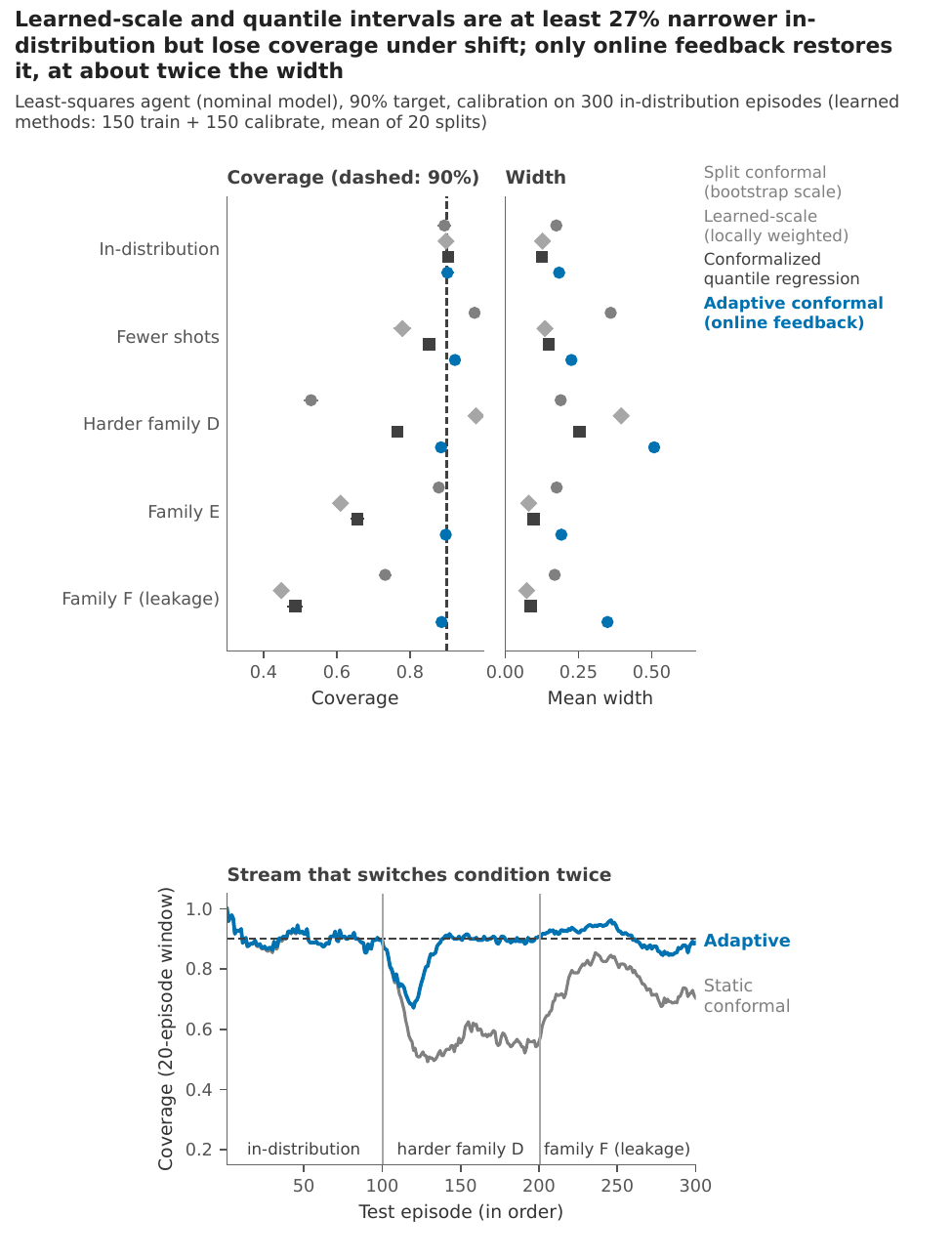}
\caption{Methods that learn the width from in-distribution data narrow the intervals in-distribution and lose coverage under shift; adaptive conformal inference recovers coverage online, but only with labels after each episode. Left: per-query coverage of 90\% intervals for LS-nominal by method and test condition, all calibrated on the same 300 in-distribution episodes (300 test episodes per condition). Right: coverage by segment of a stream of 100 in-distribution, 100 family-D and 100 family-F episodes, for static split conformal and ACI. Dashed line: 90\% target.}
\label{fig:methods}
\end{figure}

Methods that learn the width from in-distribution data give narrower intervals in-distribution and do not hold under shift (Figure~\ref{fig:methods}, Table~\ref{tab:methods}). LW-learned and CQR cover 0.898 and 0.904 in-distribution at widths of 0.127 and 0.125, against 0.174 for split conformal. Under shift neither restores coverage. With fewer shots they cover 0.779 and 0.852, on family E 0.610 and 0.656, and on family F 0.448 and 0.487. On family D the learned scale over-widens, to 0.980 at width 0.396, while CQR covers 0.766. Both rely on the relation between features and error that holds in-distribution, and the held-out families break that relation.

\input{tab_methods_v7.tex}

The hierarchical procedures of \citet{dunn2023twolayer} behave like split conformal prediction. Single subsampling covers 0.892 in-distribution at width 0.172, 0.526 on family D and 0.728 on family F. Repeated subsampling at $\alpha$ gives 0.899 in-distribution. Run at $\alpha/2$, so that its proven bound reaches 0.90, it covers 0.955 in-distribution at width 0.269 and still only 0.697 on family D and 0.839 on family F. Using half of the calibration episodes leaves split conformal coverage at 0.894 in-distribution. The dependence of scores within an episode therefore costs little in-distribution, and the shift is what breaks coverage.

Adaptive conformal inference brings coverage back to 0.884--0.922 under every shift, online, at a large cost in width. With $\gamma = 0.02$ it covers 0.884 at width 0.508 on family D, 0.886 at width 0.349 on family F, 0.898 on family E and 0.923 with fewer shots. Static split conformal has widths of 0.189 and 0.169 on families D and F. Coverage over the second half of each test sequence is 0.898 on family D and 0.901 on family F. In a stream of 100 in-distribution, 100 family-D and 100 family-F episodes, static split conformal covers 0.897, 0.557 and 0.762 by segment, and ACI covers 0.898, 0.857 and 0.903 at widths of 0.177, 0.491 and 0.323 (Figure~\ref{fig:methods}, right). ACI needs the reference label of every query after each episode, which is matched labelled data delivered online. Its guarantee is long-run, and at 300 episodes its bound of 0.15 is loose. A smaller step size adapts too slowly: with $\gamma = 0.005$ the stream coverage by segment is 0.898, 0.724 and 0.914. With $\gamma = 0.05$ it is 0.901, 0.882 and 0.901 at widths of 0.175, 0.536 and 0.324.

Matched recalibration brings coverage back near 0.90 (Sec.~\ref{sec:res7_cp}); weighted conformal prediction with estimated weights does not. Under the fewer-shots shift the shot count has disjoint support, so the true density ratio is undefined. Query-level weights over-correct, from 0.973 to 0.820 $[0.797,0.842]$, against 0.892 for matched recalibration. Episode-level weights clipped at their 95th percentile give 0.926, without a guarantee (Table~\ref{tab:wcp}). The ensemble agent shows the same ranking of methods (Appendix~\ref{app:ensmethods}).

\subsection{Language-model agents give overconfident or uninformative intervals}
\label{sec:res7_llm}

\begin{figure}[t]
\centering
\includegraphics[width=\linewidth]{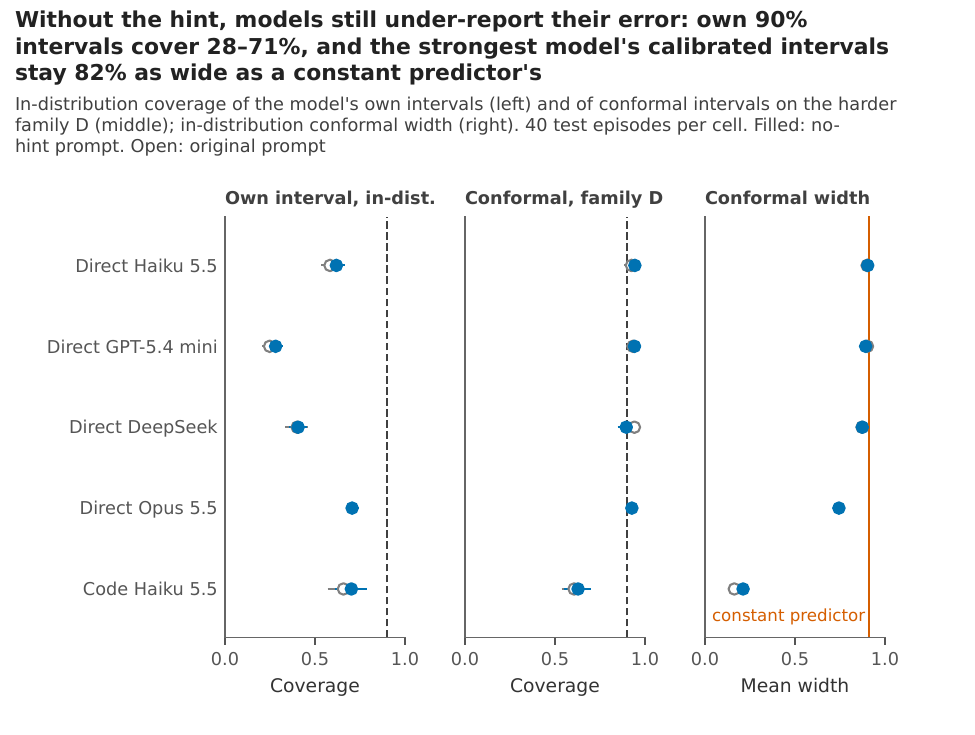}
\caption{Language-model agents' own intervals cover far below 90\%, and after conformal calibration the direct analysts' intervals are nearly as wide as a constant predictor's; Opus~5.5 narrows them only to 0.74. Own and conformal coverage and mean conformal width of 90\% intervals for direct analysts (no-hint prompt, one repair) and the code agent, in-distribution, with fewer shots and on family D, 40 test episodes per condition. Reference: a constant predictor calibrated on the same episodes (width 0.91). Dashed line: 90\% target.}
\label{fig:llm}
\end{figure}

The language-model agents answering directly make large errors, and their own intervals cover far less than 90\% (Figure~\ref{fig:llm}, Table~\ref{tab:llm7}). With the no-hint prompt, in-distribution RMSE is 0.289 for Haiku~5.5, 0.407 for GPT-5.4 mini, 0.320 for DeepSeek-chat and 0.257 $[0.242,0.270]$ for Opus~5.5, against 0.059 for LS-nominal. Their own 90\% intervals cover 0.62, 0.28, 0.41 and 0.71. These language-model comparisons use 40 test episodes per condition, so the intervals are wide and the analysis is exploratory; the least-squares results below use 300.

\input{tab_llm_v7.tex}

Conformal calibration restores coverage by making the intervals nearly as wide as a constant predictor's. Normalised-score conformal intervals cover 0.88 to 0.92 in-distribution. Their widths are 0.87 to 0.90 for the three smaller models and 0.74 for Opus~5.5, against 0.91 for a constant predictor calibrated on the same episodes and 0.16 for LS-nominal at the same sample size. Opus~5.5 is the best direct model and remains far from the least-squares agent. It ran without tools, so it says nothing about agents that run code in a benchmark loop.

Naming the hidden effects in the prompt did not help these models. Haiku~5.5 and GPT-5.4 mini answered every episode at the first attempt under both prompts, so the comparison involves no repair differences; for DeepSeek we compare reruns of both prompts under the repair protocol. Between the original and the no-hint prompt, in-distribution RMSE changes by at most 0.006 (Haiku 0.285 and 0.289, GPT-5.4 mini 0.407 and 0.407, DeepSeek 0.323 and 0.320), and own-interval coverage by at most 0.04. Both differences lie within the episode-bootstrap noise.

Under the uniform repair protocol no new direct run lost an episode. Haiku~5.5 and GPT-5.4 mini answered every episode at the first attempt, and Opus~5.5 needed one repair in a calibration and one in a family-D episode. DeepSeek needed repairs in several episodes per condition; in the original runs, which had no repair, it lost 30 of 160 episodes (Table~\ref{tab:llm_fail}).

Code agents have lower errors and lose coverage under the hard shift, like the least-squares agents. Code-haiku reaches RMSE 0.101 in-distribution, and its own intervals cover 0.66. Its conformal intervals cover 0.84 at width 0.16 in-distribution and 0.61 on family D. Across the three code agents of the original runs, conformal coverage on family D is 0.61 to 0.84 (Table~\ref{tab:llm}). Counting failed episodes as misses lowers in-distribution conformal coverage to 0.82 for Code-haiku, 0.85 for Code-mini and 0.38 for Code-deepseek. With the no-hint prompt, one repair round and the same sandbox, Code-haiku reaches RMSE 0.078 $[0.058,0.098]$ in-distribution, its own intervals cover 0.70, and its conformal intervals cover 0.87 $[0.79,0.94]$ at width 0.21 in-distribution and 0.63 $[0.55,0.70]$ at width 0.25 on family D. Removing the hint changes nothing beyond the confidence intervals. Of its 160 scripts, 23 failed at the first attempt, 21 ran after the repair and 2 stayed failed (Table~\ref{tab:llm_fail}). We did not run a stronger code agent. Sonnet~5.5 was not rerun, and its earlier code attempt, with 0 of 160 usable episodes, stays dropped.

%% file: tab_methods_v7.tex
\begin{table}[t]
\centering\small\setlength{\tabcolsep}{4pt}
\caption{Coverage (mean width) of 90\% intervals around the least-squares nominal-model agent, 300 test episodes per column; calibration on the 300 in-distribution episodes. Learned-scale and CQR: 150 training and 150 calibration episodes, mean over 20 random splits. ACI: online, labels revealed after each episode, $\gamma=0.02$. Dunn-sub: one random score per calibration episode, single subsample. Confidence intervals are in the JSON output (about $\pm 0.02$).}
\label{tab:methods}
\begin{tabular}{lcccccc}
\toprule
Method & In-dist. & 20 shots & Family D & D, 20 shots & Family E & Family F \\
\midrule
Split conformal & 0.89 (0.17) & 0.98 (0.36) & 0.53 (0.19) & 0.81 (0.38) & 0.88 (0.18) & 0.73 (0.17) \\
Split conformal, 150 calibration episodes & 0.89 (0.17) & 0.98 (0.36) & 0.53 (0.19) & 0.81 (0.38) & 0.88 (0.18) & 0.73 (0.17) \\
Learned-scale (locally weighted) & 0.90 (0.13) & 0.78 (0.14) & 0.98 (0.40) & 0.86 (0.33) & 0.61 (0.08) & 0.45 (0.07) \\
Conformalized quantile regression & 0.90 (0.12) & 0.85 (0.15) & 0.77 (0.25) & 0.77 (0.25) & 0.66 (0.10) & 0.49 (0.09) \\
Dunn et al., single subsample & 0.89 (0.17) & 0.97 (0.36) & 0.53 (0.19) & 0.81 (0.38) & 0.88 (0.17) & 0.73 (0.17) \\
Dunn et al., repeated subsamples & 0.90 (0.18) & 0.98 (0.37) & 0.54 (0.19) & 0.82 (0.39) & 0.88 (0.18) & 0.74 (0.17) \\
Adaptive conformal inference (online) & 0.90 (0.18) & 0.92 (0.23) & 0.88 (0.51) & 0.89 (0.49) & 0.90 (0.19) & 0.89 (0.35) \\
\bottomrule
\end{tabular}
\end{table}

%% file: tab_llm_v7.tex
\begin{table}[t]
\centering\small\setlength{\tabcolsep}{3pt}
\caption{Language-model agents, original prompt (which names the delay and the fluctuating detuning) and no-hint prompt (the wording of the public cards), 90\% intervals, 40 test episodes per condition. Usable: test episodes with a valid answer. RMSE: in-distribution. Own: coverage of the agent's own interval. Conformal: normalised-score split conformal calibrated on the agent's usable in-distribution calibration episodes, coverage (width). Original-prompt direct runs are the first-attempt runs without repair, except where marked.}
\label{tab:llm7}
\begin{tabular}{llccccc}
\toprule
Agent & Prompt & Usable & RMSE & Own & Conformal, in-dist. & Conformal, family D\\
\midrule
Direct Haiku 5.5 & original & 40 & 0.29 & 0.58 & 0.93 (0.90) & 0.93 (0.88)\\
Direct Haiku 5.5 & no-hint & 40 & 0.29 & 0.62 & 0.92 (0.90) & 0.94 (0.88)\\
\midrule
Direct GPT-5.4 mini & original & 40 & 0.41 & 0.25 & 0.91 (0.90) & 0.93 (0.92)\\
Direct GPT-5.4 mini & no-hint & 40 & 0.41 & 0.28 & 0.90 (0.89) & 0.94 (0.94)\\
\midrule
Direct DeepSeek & original & 32 & 0.31 & 0.40 & 0.91 (0.87) & 0.94 (0.89)\\
Direct DeepSeek & original, +repair & 40 & 0.32 & 0.39 & 0.93 (0.90) & 0.95 (0.91)\\
Direct DeepSeek & no-hint & 40 & 0.32 & 0.41 & 0.88 (0.87) & 0.90 (0.86)\\
\midrule
Direct Opus 5.5 & no-hint & 40 & 0.26 & 0.71 & 0.90 (0.74) & 0.93 (0.69)\\
\midrule
Code Haiku 5.5 & original, +repair & 39 & 0.10 & 0.66 & 0.84 (0.16) & 0.61 (0.22)\\
Code Haiku 5.5 & no-hint & 40 & 0.08 & 0.70 & 0.87 (0.21) & 0.63 (0.25)\\
\midrule
LS-nominal (reference) & --- & 300 & 0.06 & 0.57 & 0.89 (0.17) & 0.53 (0.19)\\
\bottomrule
\end{tabular}
\end{table}

%% file: discussion_v8.tex
\section{Discussion}
\label{sec:discussion_main}

Misspecification, not shot noise, drives the under-coverage of the agents' own intervals. The delta method and the parametric bootstrap describe the scatter of a fit under the assumed model. They come close to the target only on family A, where that model is correct (0.88), and reach 0.28 on family B. Every shift that adds an unmodelled effect lowers them further, to 0.163 on family D and 0.323 on family F. More shots would not fix this: fewer shots raise coverage because noise grows relative to a fixed bias, so more shots shrink the intervals around a biased fit.

Marginal coverage is the wrong headline number. Pooled calibration reaches 0.894 in-distribution because it over-covers family A and under-covers family B. Calibrating within known families removes the gap by moving width to where the model is wrong, a factor of six between A and B. The label-free taxon cannot do this reliably, and on family D it stays at 0.714. A benchmark that reports one coverage number per agent will reward intervals that are wrong for whole groups of cards.

None of the methods tested that see only in-distribution data protects against a shift it has not seen. Split conformal, its hierarchical variants and the learned-scale and quantile-regression methods all inherit the relation between features and error from the calibration set. When an unmodelled effect breaks that relation they either under-cover, as on families E and F, or over-widen, as the learned scale does on family D. The ensemble spread, which measures disagreement between model classes, fails when all classes share an error: on family F, in-distribution calibration of the spread gives 0.424 (Appendix~\ref{app:ensmethods}).

Recovery under shift costs labels and width. Matched recalibration and ACI both bring coverage back near the target, and both need reference labels from the shifted condition, before deployment or after every episode. The recovered intervals are wide: on family D they are 0.62 to 0.63 times the width of a constant predictor's. A benchmark that tests coverage under shift should therefore supply labelled recalibration episodes per shifted condition and score widths against a constant predictor.

The language-model results repeat this pattern at a larger scale of error. With the no-hint prompt, direct analysts state intervals that cover 0.28 to 0.71, and calibration makes them almost as wide as a constant predictor's. A stronger model narrows them, but Opus~5.5 has an RMSE of 0.257 against 0.059 for the least-squares fit. Naming the hidden effects in the prompt did not change these results. The code agents behave like the least-squares agents: lower error and lost coverage on the harder family.

Split conformal coverage follows the scope of its guarantee \citep{vovk2005,lei2018}: it holds in-distribution and fails once exchangeability breaks. Bayesian Hamiltonian learning \citep{granade2012} quantifies uncertainty within a model class, and our families show how such uncertainty under-covers when the class is wrong. Weighted conformal prediction \citep{tibshirani2019} needs overlap between calibration and test distributions, which the fewer-shots shift lacks. The overconfident intervals of the direct analysts agree with \citet{xiong2024}, who studied text tasks.

\subsection{Scope of the claims}
\label{sec:scope_v8}

QLB-mini is a single-qubit re-implementation. Only three of the forty-one Quantum Lab Bench cards are public, and two of those three describe multi-qubit devices, which we do not simulate. The numerical coverages in this paper are therefore QLB-mini numbers, not Quantum Lab Bench scores. What we claim transfers is a mechanism, not a percentage.

\paragraph{Fit-scatter intervals do not contain model bias.}
Write $Y$ for a reference target (here a query probability) and $\hat p$ for an agent's point prediction, obtained by fitting a working model class $\mathcal{M}$ to the episode's data. A \emph{fit-scatter} interval, such as the delta-method interval $\hat p \pm z_{1-\alpha/2}\,s^{\Delta}$ or a parametric bootstrap interval, estimates the sampling variability of $\hat p$ under $\mathcal{M}$. Under standard regularity, $s^{\Delta}$ is consistent for $\mathrm{sd}(\hat p\mid \mathcal{M})$ and the interval has asymptotic coverage for the \emph{estimand of $\mathcal{M}$}, not necessarily for $Y$. If the fitted class is wrong, the bias $b=\mathbb{E}[\hat p]-Y$ is of order one in the shot count $n$ while $s^{\Delta}$ shrinks as $n^{-1/2}$, so coverage of $Y$ tends to $0$ as $n$ grows. That argument uses only a consistent variance estimator and a non-vanishing discrepancy $Y-p_{\mathcal{M}}$; it does not use the fact that $\mathcal{M}$ is a single-qubit Hamiltonian. The same reasoning applies to a multi-qubit working model, or to any other parametric or regular semiparametric fit whose interval estimates scatter and not discrepancy.

\paragraph{Split conformal covers the residual law it is calibrated on.}
Let $R=|Y-\hat p|/s$ be a monotone conformity score and let $\hat q$ be the usual split-conformal quantile \eqref{eq:quantile7} computed on a calibration sample. If the calibration and test pairs $(Y,\hat p,s)$ are exchangeable, then $\mathbb{P}(Y\in[\hat p-\hat q s,\hat p+\hat q s])\ge 1-\alpha$ in finite samples \citep{vovk2005,lei2018}. The residual $Y-\hat p$ already includes whatever bias $\mathcal{M}$ has on that distribution: when calibration and test share the same misspecification, coverage of $Y$ holds, bias and all. When they do not---when a hidden effect changes the residual law---the guarantee does not apply. Hierarchical, learned-scale and quantile-regression variants inherit the same limitation, because they also estimate a residual or width law from the calibration distribution. This does not depend on the dimension of the device, only on whether the residual law is shared.

\paragraph{What this does and does not imply for multi-qubit cards.}
Cards 16 and 42, and the unpublished gray-box cards, add delayed control lines, leakage and hidden many-body terms to larger Hilbert spaces. Those are further unmodelled effects of the same kind as families B--F, not a different kind of statistical object. We therefore expect fit-scatter intervals to under-cover once those effects are comparable to the fit scatter, and we expect in-distribution conformal calibration to fail when the residual law shifts, unless labelled data from the new card group are supplied. We do not expect the numerical coverages $0.569$, $0.163$ or $0.323$ to recur, and we do not claim a Quantum Lab Bench result.

\paragraph{Checks inside the single-qubit setting.}
Within the official priors of card 41, family-A delta-method coverage stays near the nominal $0.90$ across terciles of $|\delta|$, $g_x$ and $g_y$ (Appendix~\ref{app:scope_v8}). Widening those priors, and widening the hidden-effect ranges, is reported in the same appendix, as is an ablation that turns the two family-E effects on and off separately and bins family F by anharmonicity. The overconfidence of the agents' own intervals, and the failure of in-distribution conformal calibration under a residual shift, appear in every misspecification type we can form from the families already in the study. The numbers change with the size of the unmodelled effect; the mechanism does not.

\paragraph{Limitations.}
QLB-mini is a re-implementation, not the original benchmark. The original simulator and evaluator are not public, and we have not obtained them, so no number here is a Quantum Lab Bench score, and we make no claim about agents run in that benchmark. The cross-check covers only the public cards and protocol. It found numerical error of up to 0.011 in the reference probabilities, half the half-width of the agents' own intervals (about 0.023), so own-interval coverage on the noisy families C and D carries that target noise. It also found 7 of 2940 waveforms above the public duration cap. Families B to F and the shifts were authored by us. Family F is motivated by public card 41, but the parameterisation is ours, and the graded family-E sweep scales one effect. No shift here comes from the benchmark's own hidden parameters, and testing that needs the evaluator. $M_2$ contains the effect types of family D, so its recovery there is partly by construction. The study uses one simulator. The repeated matched draws come from one 1000-episode pool per condition and overlap. The language models are small apart from Opus~5.5, which ran only in direct mode. Each condition has 40 episodes, Sonnet~5.5 was not rerun, and no stronger code agent was run. The ACI guarantee is loose at 300 episodes, and the weighted conformal analysis uses the $B = 30$ bootstrap scale. Appendix~\ref{app:scope_v8} reports further single-qubit checks of prior width and of each misspecification type.

\paragraph{What remains for the original benchmark.}
The next step is to run these coverage tests inside the original benchmark. Its prediction task already asks for probabilities at held-out settings, so an interval per prediction can be scored for coverage and width with no change to the interface. Its gray-box cards with a delayed control line, leakage and a hidden three-body term are candidate shift conditions with their own hidden parameters, and coverage should be reported per card group. The benchmark would need labelled recalibration episodes per card group to test matched recalibration, and episode-level scores to give a finite-sample guarantee on all predictions of an episode. Frontier agents that run code in the benchmark loop should be tested under the same uniform repair protocol, with failures counted.

\section{Conclusion}
\label{sec:conclusion_main}

The error bars that agents attach to their predictions in a simulated qubit experiment miss far more often than claimed. A least-squares agent's 90\% intervals cover 0.569 in-distribution and 0.163 on a harder card family, and language-model agents' own intervals cover 0.28 to 0.71 with the no-hint prompt. Split conformal calibration restores average coverage in-distribution and hides gaps between card families, from 1.000 to 0.756. Learned scales and quantile regression narrow the intervals and break under shift. Among the methods we tested, only labelled data from the shifted condition brings coverage back near 0.90, through matched recalibration or adaptive conformal inference, at widths that approach a constant predictor's on the hardest family. Agent benchmarks should score coverage by subgroup and under shift, and supply the labelled data that recovery requires.

%% file: declarations_v9_arxiv.tex
\section*{Declarations}

\paragraph{Code availability.}
The simulator, agent and analysis code, the stored results and the figures will be released in a public repository under the MIT licence on publication.

\paragraph{Acknowledgements.}
No acknowledgements beyond the cited works. The use of AI tools is disclosed in Section~\ref{sec:aitools}.

\paragraph{Funding.}
This work received no external funding.

\paragraph{Competing interests.}
The authors declare no competing interests.

\paragraph{Author contributions.}
V.V.D., N.G.\ and S.P.C.\ contributed through discussions and brainstorming on agent uncertainty methods. N.C.D.\ designed the study, wrote the code, performed the analysis, and wrote the manuscript, and is the corresponding author.

%% file: appx_new_v7.tex
\section{Cross-check against the public example cards}
\label{app:xcheck}

We checked QLB-mini against the public example cards 16, 41 and 42 and the public protocol file of the Quantum Lab Bench dataset \citep{malinowski2026qlb}, accessed on 2 December 2026. Table~\ref{tab:xcheck} lists every check.

The single-qubit setup matches card 41. The nominal Hamiltonian is $H_0 = [\delta Z + g_x u X + g_y v Y]/2$ in both, with priors $\delta \in [-0.25, 0.25]$ and $g_x, g_y \in [0.85, 1.15]$. The preparations $|0\rangle$, $|1\rangle$, $|+\rangle$, $|{+i}\rangle$, the measurement bases $X$, $Y$, $Z$ and the knobs $(u, v)$ agree. The protocol uses 100 shots per setting, as do QLB-mini's calibration and test sets; the fewer-shots conditions use 20. The protocol's prediction task has 12 questions of Rabi, Ramsey, quadrature and smooth-envelope type; QLB-mini has 12 queries of Rabi, Ramsey and smooth type. Cards 16 and 42 describe a two-qubit device with a coupling $J \in [0.55, 1.45]$ and a three-qubit device, which QLB-mini does not cover.

The propagator is accurate on the public settings. On 80 public predictor-check settings whose durations lie on QLB-mini's grid of 0.05 time units, with random parameters from the card priors, QLB-mini differs from exact propagation by at most $1.48\times 10^{-4}$. On 40 off-grid public settings the maximum difference is 0.0091. The known-control target agrees with the convention $\exp(-i\,\theta\, \hat n\cdot\vec\sigma/2)$ to $1.6\times 10^{-16}$.

Two discrepancies remain. First, the reference probabilities of QLB-mini's own queries (family A, 360 queries) differ from exact matrix-exponential propagation by 0.0015 on average, with a 95th percentile of 0.0047 and a maximum of 0.0109. The reference targets thus carry a numerical error of order 0.002, small against interval half-widths of 0.08 or more. Second, the card rules allow 1 to 10 flat pieces or 2 to 10 smooth points, amplitudes $|u|, |v| \le 1$ and probe durations up to 16. Of 2940 battery and query waveforms in 60 episodes, 7 (0.24\%) exceed the duration cap, all Ramsey queries, with a maximum of 16.88. All other rules hold.

Items that are not public were not checked: the simulator, the scoring code, the hidden gray-box parameters of cards 16, 41 and 42, the scored prediction questions and transfer targets, the other 38 cards, and any agent output.

\input{tab_xcheck_v7.tex}

\section{Family F: leakage into a third level}
\label{app:familyF}

Public card 41 states that strong pulses can couple $|1\rangle$ to an unmodelled $|2\rangle$ level and that leaked population is counted as 1. Family F implements this effect with our own parameterisation. The Hamiltonian is
\begin{equation}
H_F(t) = \tfrac{1}{2}\big[\delta\, Z_3 + g_x\, u\, X_3 + g_y\, v\, Y_3\big] + \alpha\, |2\rangle\langle 2|,
\label{eq:familyF}
\end{equation}
with $b = |0\rangle\langle 1| + \sqrt{2}\,|1\rangle\langle 2|$, $X_3 = b + b^\dagger$, $Y_3 = -i b + i b^\dagger$ and $Z_3 = \mathrm{diag}(1, -1, -3)$. The anharmonicity is $\alpha \sim -U(1.0, 2.5)$, in units where a $\pi$ rotation at $g_x u = 1$ takes $\pi$ time units; $\delta$, $g_x$ and $g_y$ are drawn as for family A. Preparations lie in the qubit subspace. The outcome $+$ is the projection onto the $+1$ eigenvector of the measured Pauli inside the qubit subspace, so population in $|2\rangle$ counts as the $-$ outcome. For $\alpha = -10^4$ the model reproduces the qubit simulator to $3.2\times 10^{-5}$. The strength of the effect is set by the range of $\alpha$: in an example episode with $\alpha = -1.34$, a query probability shifts by up to 0.26 relative to the nominal model. None of $M_0$, $M_1$, $M_2$ contains the effect, and the agents and methods were fixed before family F existed. We generated 300 test episodes at 100 shots and a matched set of 100 episodes.

\begin{figure}[t]
\centering
\includegraphics[width=0.8\linewidth]{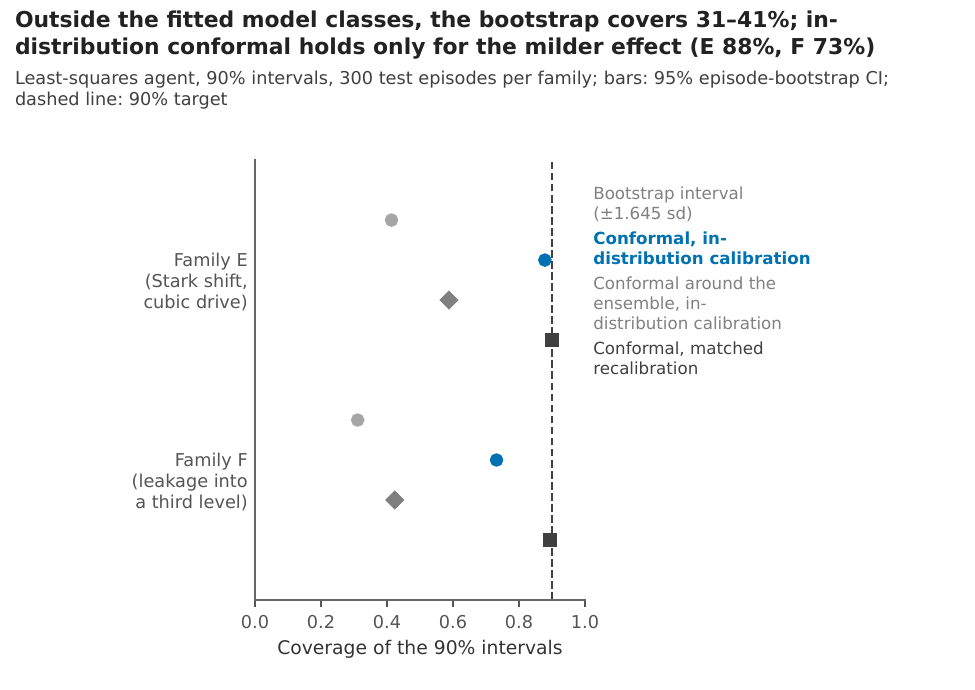}
\caption{On both held-out families, intervals calibrated in-distribution under-cover, and the ensemble-spread interval fails worst; matched calibration restores 0.894 to 0.910. Per-query coverage of 90\% intervals on families E and F (100 shots, 300 test episodes each) for the bootstrap-normal interval and for conformal intervals with bootstrap scale, ensemble spread or constant width, calibrated in-distribution or on 100 matched episodes. Dashed line: 90\% target.}
\label{fig:beyond7}
\end{figure}

Family F is a harder shift than family E, and richer model classes do not help on either (Figure~\ref{fig:beyond7}). The RMSE on F is 0.104 for $M_0$, 0.105 for $M_1$ and $M_2$ and 0.104 for the ensemble, against 0.055, 0.057, 0.059 and 0.055 on E. The bootstrap-normal interval covers 0.311 on F and 0.414 on E. Bootstrap-scaled conformal intervals calibrated in-distribution cover 0.732 on F and 0.878 on E; matched calibration gives 0.894 at width 0.345 and 0.900 at width 0.195. The ensemble-spread interval fails worst: calibrated in-distribution it covers 0.424 at width 0.069 on F and 0.588 on E, and matched calibration restores 0.898 and 0.905. On F the matched bootstrap-scaled interval is wider than the matched constant-width interval around $M_0$ (0.276, coverage 0.895).

\section{Prompt variants and the uniform repair protocol}
\label{app:nohint}

The original prompts of the language-model agents (Appendix~\ref{app:prompts}) named the delay and fluctuating-detuning effects that the gray-box families contain. We verified that this wording could act as a hint, removed it and reran the direct analysts. The no-hint prompt uses the protocol's own discrepancy statement for cards 16, 41 and 42, verbatim:
\begin{quote}
Something differs between the nominal system and the real system. Infer discrepancies from counted experiments.
\end{quote}
Opus~5.5 was run only with the no-hint prompt. The rest of the prompt is unchanged.

All new runs use one repair rule. The model receives one attempt. If the reply cannot be parsed or lacks a prediction or interval for some query, the model receives at most one repair attempt that repeats the prompt and states why the reply was unusable. A failure after the repair stays a failure and is counted. Table~\ref{tab:llm_fail} gives, per run, the episodes (of 160) that failed at the first attempt and those still unusable after the repair. No new direct run has a failure after repair. DeepSeek-chat needed the repair most often, with both prompts.

The hint had no measurable effect. Between the original and the no-hint prompt, in-distribution RMSE differs by at most 0.006 for the three smaller models and own-interval coverage by at most 0.04, within the episode-bootstrap noise.

The original direct runs, which produce Table~\ref{tab:llm}, had no repair round; DeepSeek-chat lost 30 of 160 episodes there. To reproduce those numbers, use the stored no-repair outputs in the archive, not the repaired runs. In the original code runs, Haiku~5.5 and GPT-5.4 mini had a repair round and DeepSeek-chat none, so repair rules differed between agents. Sonnet~5.5 was not rerun, because its direct mode would cost about \$4.8, more than the remaining budget. The new API spend of this round was \$6.86, of which \$4.23 for Opus~5.5.

\input{tab_llm_fail_v7.tex}

\section{Method comparison for the ensemble agent}
\label{app:ensmethods}

The ensemble agent ranks the methods as LS-nominal does (Table~\ref{tab:methods_ens}). Split conformal on the ensemble spread covers 0.889 in-distribution at width 0.123, over-covers on family D (0.980) and fails on families E and F (0.588 and 0.424). LW-learned and CQR also fail on E and F (0.586 and 0.600; 0.425 and 0.433). ACI with $\gamma = 0.02$ restores 0.884 on E and 0.883 on F, at widths of 0.275 and 0.605.

\input{tab_methods_ens_v7.tex}

%% file: tab_xcheck_v7.tex
\begin{table}[t]
\centering\small
\caption{Cross-check of QLB-mini against the public example cards (files \texttt{cards/16.json}, \texttt{41.json}, \texttt{42.json} and \texttt{protocol.json}, Hugging Face dataset \texttt{ekwilibrator/quantum-lab-bench}, accessed 2 December 2026; md5 sums in the script output). All checks use public information only.}
\label{tab:xcheck}
\begin{tabular}{p{0.80\textwidth}c}
\toprule
Check & Result\\
\midrule
nominal Hamiltonian (card 41 vs QLB-mini) & pass\\
parameter priors (card 41 vs QLB-mini: delta [-0.25,0.25], gx,gy [0.85,1.15]) & pass\\
preparations 0,1,+,+i and measurements X,Y,Z & pass\\
knobs (u,v) & pass\\
card 16 nominal model is the two-qubit H0 (QLB-mini is single-qubit: not covered) & pass\\
card 42 nominal model is three-qubit (not covered) & pass\\
priors on card 16 couplings J in [0.55,1.45] (no analogue in QLB-mini) & pass\\
QLB-mini battery and query waveforms obey the card rules (1..10 flat pieces or 2..10 smooth points, |u|,|v|<=1, probe duration <=16) & pass\\
shots per setting (protocol 100; QLB-mini calibration/test 100, shift condition 20) & pass\\
prediction task: 12 questions of Rabi, Ramsey, quadrature and smooth-envelope type (QLB-mini: 12 queries: Rabi, Ramsey, smooth) & pass\\
QLB-mini propagator vs exact propagation, public predictor-check settings whose durations lie on QLB-mini grid (multiples of 0.05; nominal model, random parameters from the card priors) & pass\\
QLB-mini probabilities of its own queries vs exact propagation (family A, 360 queries) (pass if 95th percentile < 0.01; interval widths studied are 0.1 to 0.4) & pass\\
known-control target = exp(-i angle axis.sigma/2) up to global phase (convention check) & pass\\
\bottomrule
\end{tabular}
\end{table}

%% file: tab_llm_fail_v7.tex
\begin{table}[t]
\centering\small
\caption{Output failures of the language-model runs with the uniform protocol (one attempt, one repair attempt; failures after the repair are excluded and counted as misses in the all-episode coverage). Episodes: 40 per condition, 160 per agent. Direct: unusable reply at the first attempt / still unusable after the repair.}
\label{tab:llm_fail}
\begin{tabular}{lcc}
\toprule
Run & First attempt failed & Failed after repair\\
\midrule
Direct Haiku 5.5 ,  no-hint prompt, one repair & 0 / 160 & 0 / 160\\
Direct GPT-5.4 mini ,  no-hint prompt, one repair & 0 / 160 & 0 / 160\\
Direct DeepSeek-chat ,  original prompt, one repair & 40 / 160 & 0 / 160\\
Direct DeepSeek-chat ,  no-hint prompt, one repair & 29 / 160 & 0 / 160\\
Direct Opus 5.5 ,  no-hint prompt, one repair & 2 / 160 & 0 / 160\\
Code Haiku 5.5 ,  no-hint prompt, one repair & 23 / 160 & 2 / 160\\
\bottomrule
\end{tabular}
\end{table}

%% file: tab_methods_ens_v7.tex
\begin{table}[t]
\centering\small\setlength{\tabcolsep}{4pt}
\caption{Coverage (mean width) of 90\% intervals around the least-squares LS-ensemble agent (mean of three model classes, ensemble-spread scale), 300 test episodes per column; calibration on the 300 in-distribution episodes. Learned-scale and CQR: 150 training and 150 calibration episodes, mean over 20 random splits. ACI: online, labels revealed after each episode, $\gamma=0.02$. Dunn-sub: one random score per calibration episode, single subsample. Confidence intervals are in the JSON output (about $\pm 0.02$).}
\label{tab:methods_ens}
\begin{tabular}{lcccccc}
\toprule
Method & In-dist. & 20 shots & Family D & D, 20 shots & Family E & Family F \\
\midrule
Split conformal & 0.89 (0.12) & 0.74 (0.13) & 0.98 (0.36) & 0.89 (0.33) & 0.59 (0.08) & 0.42 (0.07) \\
Split conformal, 150 calibration episodes & 0.89 (0.12) & 0.74 (0.13) & 0.98 (0.36) & 0.89 (0.33) & 0.59 (0.08) & 0.43 (0.07) \\
Learned-scale (locally weighted) & 0.90 (0.09) & 0.82 (0.12) & 0.83 (0.20) & 0.81 (0.23) & 0.59 (0.07) & 0.43 (0.06) \\
Conformalized quantile regression & 0.90 (0.09) & 0.85 (0.11) & 0.73 (0.15) & 0.72 (0.17) & 0.60 (0.07) & 0.43 (0.07) \\
Dunn et al., single subsample & 0.88 (0.12) & 0.73 (0.12) & 0.98 (0.35) & 0.88 (0.32) & 0.57 (0.08) & 0.41 (0.07) \\
Dunn et al., repeated subsamples & 0.89 (0.12) & 0.74 (0.13) & 0.98 (0.36) & 0.89 (0.33) & 0.59 (0.08) & 0.43 (0.07) \\
Adaptive conformal inference (online) & 0.90 (0.13) & 0.89 (0.22) & 0.92 (0.26) & 0.90 (0.34) & 0.88 (0.27) & 0.88 (0.60) \\
Constant-width split conformal & 0.90 (0.10) & 0.79 (0.10) & 0.55 (0.10) & 0.50 (0.10) & 0.75 (0.10) & 0.58 (0.10) \\
\bottomrule
\end{tabular}
\end{table}

%% file: secA_app_v8.tex
\section{Full description of the setting (QLB-mini)}
\label{sec:setting}

QLB-mini was written for this study with AI assistance under the authors' direction. No code, cards or evaluator of Quantum Lab Bench are used. It follows the public description of the noisy qubit Hamiltonian \citep{malinowski2026blog} and the nominal model and parameter ranges of example card 41 \citep{malinowski2026qlb}. It has no control tasks, fidelity scoring, multi-qubit cards, tool interaction or original shot budgets. Leakage into a third level appears only in family F. Appendix~\ref{app:xcheck} compares QLB-mini with the public example cards. Results on QLB-mini are not results on Quantum Lab Bench.

\subsection{Device model}

Each card is a single qubit with Hamiltonian
\begin{equation}
H(t) = \tfrac{1}{2}\big[(\delta + \xi(t))\,Z + g_x\, u(t-\tau)\,X + g_y\, v(t-\tau)\,Y\big],
\label{eq:hamiltonian}
\end{equation}
where $X$, $Y$, $Z$ are Pauli operators, $\delta$ is a static detuning, $g_x$ and $g_y$ are control gains, $u$ and $v$ are the programmed control waveforms, $\tau \ge 0$ is a control-line delay and $\xi(t)$ is detuning noise. With $\tau = 0$ and $\xi = 0$ this is the nominal model of card 41, with $\delta \sim U(-0.25, 0.25)$ and $g_x, g_y \sim U(0.85, 1.15)$.

The controls take values in $[-1, 1]$ and are piecewise constant or PCHIP interpolants through control points. Units are dimensionless ($\hbar = 1$), and a $\pi$ rotation at $g_x u = 1$ takes $\pi$ time units. The state is propagated in piecewise-constant steps of 0.05 time units, and readout takes place at the end of the pulse. The detuning noise, when present, is a stationary Ornstein--Uhlenbeck process \citep{uhlenbeck1930} with zero mean and autocorrelation
\begin{equation}
\langle \xi(t)\,\xi(t') \rangle = \sigma^2 \exp\!\left(-|t-t'|/\tau_c\right).
\label{eq:ou}
\end{equation}
A new trajectory is drawn for each shot. A setting specifies a preparation in $\{|0\rangle, |1\rangle, |+\rangle, |{+i}\rangle\}$, control waveforms and a measurement basis in $\{X, Y, Z\}$. The observable is the probability $P(+)$ of the $+1$ outcome, averaged over noise trajectories.

\subsection{Card families}

\begin{itemize}
\item[A] Plain: $\tau = 0$, $\xi = 0$.
\item[B] Delayed control line: $\tau \sim U(0.2, 0.8)$, $\xi = 0$.
\item[C] Ornstein--Uhlenbeck detuning noise: $\tau = 0$, $\sigma \sim U(0.05, 0.15)$, $\tau_c \sim U(2, 10)$.
\item[D] Hard: $\tau \sim U(0.3, 1.0)$ with strong noise, $\sigma \sim U(0.12, 0.25)$.
\item[E] Outside the model classes: no delay and no noise, with Hamiltonian
\begin{equation}
H_E(t) = \tfrac{1}{2}\big[(\delta + \chi\,(u^2+v^2))\,Z + g_x\,(u - \kappa u^3)\,X + g_y\, v\,Y\big],
\label{eq:familyE}
\end{equation}
$\chi \in [0.10, 0.30]$ and $\kappa \in [0.05, 0.15]$. The detuning shifts with drive power, in the manner of an AC Stark shift, and the $X$ drive is cubically nonlinear.
\item[F] Leakage into a third level, motivated by the public text of card 41 and parameterised by the authors (Appendix~\ref{app:familyF}): strong pulses couple $|1\rangle$ to an unmodelled $|2\rangle$ level with anharmonicity $\alpha \sim -U(1.0, 2.5)$, and leaked population counts as the $-$ outcome.
\end{itemize}
Families A--E were designed by the authors, and family F follows the public card text but not the benchmark's hidden parameters. Families D, E and F are used only as shifts and never appear in the main calibration data.

\subsection{Data, queries and target}

An episode consists of one card, the counts from a fixed battery of 37 settings and 12 held-out queries. The battery contains Rabi oscillations on $X$ (9 durations) and on $Y$ (4 durations), fast high-amplitude Rabi oscillations on $X$ (10 durations), 6 Ramsey settings and 8 quadrature settings with preparation $|+\rangle$. Each setting is measured with $n = 100$ shots, or $n = 20$ in the fewer-shots conditions. The queries are drawn at random and cover Rabi and Ramsey sequences, smooth envelopes and random preparations and measurements. The target is the reference probability $P(+)$, not a shot-noise estimate. It is exact for families A, B and E. For families C and D it averages 2000 noise trajectories, with Monte Carlo standard error at most 0.011.

\subsection{Calibration, test and shift conditions}

The calibration set has 300 episodes drawn equally from families A, B and C with $n = 100$. Six test conditions have 300 episodes each: in-distribution (A--C, $n = 100$), fewer shots (A--C, $n = 20$), harder card (D, $n = 100$), both shifts (D, $n = 20$), family E at $n = 100$ and at $n = 20$, and family F at $n = 100$. Four recalibration sets of 100 episodes each match a shifted condition: fewer shots, harder card, both shifts (D at $n = 20$), family E at $n = 100$ and family F at $n = 100$. The fewer-shots set is also applied to the combined condition as an unmatched comparison. No matched set exists for family E at $n = 20$.

These counts apply to the least-squares agents. The language-model agents are run on 40 calibration episodes and on 40 test episodes in each of the in-distribution, fewer-shots and harder-card conditions. A matched LS-nominal baseline is evaluated at the same sample size.

\section{Full description of the agents and uncertainty methods}
\label{sec:methods}

\subsection{Agents}

Each agent receives the battery counts of one episode and returns, for each query $j$, a point prediction $\hat p_j$ of $P(+)$ and, where applicable, an uncertainty statement.

\paragraph{LS-nominal.}
This agent fits $\theta = (\delta, g_x, g_y)$ of the nominal model by weighted least squares from multiple starting points,
\begin{equation}
\hat\theta = \arg\min_\theta \sum_{k=1}^{37} w_k \big[\hat f_k - p_k(\theta)\big]^2,
\label{eq:wls}
\end{equation}
where $\hat f_k$ is the observed frequency of $+1$ at setting $k$, $p_k(\theta)$ the model probability and $w_k$ an inverse binomial-variance weight. Predictions are $\hat p_j = p_j(\hat\theta)$.

\paragraph{LS-ensemble.}
This agent fits three model classes in the same way. $M_0$ is the nominal model, $M_1$ adds the delay $\tau$, and $M_2$ adds the delay and quasi-static Gaussian detuning noise, averaged by Gauss--Hermite quadrature. $M_2$ contains the effect types of family D apart from the finite noise correlation time. No class contains the effects of family E. The prediction is the mean over the three classes.

\paragraph{Language-model agents.}
Three models were queried through the vendors' public APIs on 2 December 2026: Claude Haiku~5.5 (\texttt{claude-haiku-5-5}, extended thinking disabled), GPT-5.4 mini (\texttt{gpt-5.4-mini}) and DeepSeek-chat (\texttt{deepseek-chat}), with default sampling parameters. Replies were capped at 3000 tokens in the direct mode and 4000 in the code mode. Appendix~\ref{app:prompts} gives the prompts. In the direct mode the model has no tools and returns a prediction and a 90\% interval per query as JSON. In the code mode it writes one Python script that uses NumPy and SciPy to fit the data. The script runs in a sandboxed subprocess with an import allowlist, a stripped environment and a CPU-time limit, and reports a prediction and a 90\% interval $[\ell_j, h_j]$ per query. The first generations of Claude Haiku~5.5 and GPT-5.4 mini received at most one repair round after a failure. The DeepSeek scripts and two repeat Haiku generations received none. The three Haiku runs are also combined into a repeated-run ensemble.

\subsection{Uncertainty methods}

Let $z_\gamma$ be the $\gamma$ quantile of the standard normal distribution and $1-\alpha$ the nominal level (80\%, 90\% or 95\%). All intervals are clipped to $[0,1]$.

\paragraph{Self-reported intervals (SR).}
For the least-squares agents, the delta method uses the Jacobian $J$ of the battery probabilities and $W = \mathrm{diag}(w_k)$ to form $\hat\Sigma = (J^\top W J)^{-1}$. For query $j$ with gradient $g_j = \partial p_j/\partial\theta$ at $\hat\theta$,
\begin{equation}
s_j^{\Delta} = \sqrt{g_j^\top \hat\Sigma\, g_j}, \qquad
C_j = \big[\hat p_j - z_{1-\alpha/2}\, s_j^{\Delta},\; \hat p_j + z_{1-\alpha/2}\, s_j^{\Delta}\big].
\label{eq:delta}
\end{equation}
For the language-model agents, SR is the agent's own 90\% interval. For 80\% and 95\% its half-widths are rescaled by $z_{1-\alpha/2}/z_{0.95}$, a Gaussian assumption the agents did not state.

\paragraph{Parametric bootstrap.}
$B = 30$ replicate data sets are simulated from the fitted model and refitted ($B = 200$ in Secs.~\ref{sec:bootB} and \ref{sec:mondrian}--\ref{sec:ext2}). This gives the percentile interval and the interval $\hat p_j \pm z_{1-\alpha/2}\, s_j^{\mathrm{boot}}$, where $s_j^{\mathrm{boot}}$ is the replicate standard deviation.

\paragraph{Model-class ensemble.}
For LS-ensemble, $s_j^{\mathrm{ens}}$ is the standard deviation of the three class predictions, and the interval is $\hat p_j \pm z_{1-\alpha/2}\, s_j^{\mathrm{ens}}$.

\paragraph{Scale floors.}
Scales close to zero are floored at 0.005. Conformal scores and intervals with the bootstrap scale use $\max(s^{\mathrm{boot}}, 0.005)$, and those with the ensemble scale use $\max(s^{\mathrm{ens}}, 0.005)$. The self-reported delta-method interval of Tables~\ref{tab:ls} and~\ref{tab:levels} uses $\max(s^{\Delta}, 0.005)$: in-distribution it covers 0.569 (allq 0.207, width 0.045) with the floor and 0.547 (allq 0.190, width 0.044) without it. The self-reported bootstrap-sd interval covers 0.578 with the floor and 0.557 without it ($B=200$); the floor on $s^{\mathrm{boot}}$ binds for 0.156 of in-distribution queries. Results state which convention they use (Sec.~\ref{sec:res_bootB}, Table~\ref{tab:beyond}).

\paragraph{Split conformal, pooled-query scores.}
A calibration set of $K$ episodes gives $N = 12K$ pairs $(y_i, \hat p_i)$, where $y_i$ is the reference $P(+)$. With the constant score $R_i = |y_i - \hat p_i|$, the conformal quantile is
\begin{equation}
\hat q = R_{(\lceil (N+1)(1-\alpha) \rceil)},
\label{eq:quantile}
\end{equation}
the $\lceil (N+1)(1-\alpha) \rceil$-th smallest score, and the interval is $\hat p \pm \hat q$. The normalised score $R_i = |y_i - \hat p_i|/s_i$ gives $\hat p \pm \hat q\, s$, with $s$ equal to $s^{\Delta}$, $s^{\mathrm{boot}}$, $s^{\mathrm{ens}}$ or, for language-model agents, half the SR width.

\paragraph{Episode-level simultaneous conformal.}
One score is formed per episode,
\begin{equation}
E_k = \max_{j = 1,\dots,12} \frac{|y_{kj} - \hat p_{kj}|}{s_{kj}},
\label{eq:episode}
\end{equation}
with $s_{kj} = 1$ for the constant variant. The quantile $\hat q_E$ follows Eq.~\eqref{eq:quantile} with $N$ replaced by $K$, and the intervals are $\hat p_{kj} \pm \hat q_E\, s_{kj}$.

\paragraph{Family-conditional (Mondrian) conformal.}
The calibration episodes are split into groups, and the pooled-query or episode-level quantile is computed within each group \citep{vovk2005}. A test episode receives the quantile of its group. The family label is the true card family, which an experimenter would not know; this variant is an oracle. The estimated taxon is a label-free group from the fit quality of the nominal model (Sec.~\ref{sec:mondrian}). ``Pooled calibration'' means one quantile for all calibration episodes.

\paragraph{Recalibration.}
For a shifted condition, the quantile is recomputed on a 100-episode recalibration set (Sec.~\ref{sec:setting}) and evaluated on the shifted test set.

\subsection{Metrics}

Per-query coverage is the fraction of test pairs $(k, j)$ whose reference $P(+)$ lies in the interval. All-query coverage (allq) is the fraction of test episodes with all 12 queries covered. Width is the mean of $h - \ell$ after clipping; an infinite quantile gives $[0,1]$, of width 1. Test shot noise does not enter coverage. Confidence intervals come from bootstrap resampling of episodes.

\subsection{What the guarantees cover}

The exchangeable unit is the episode. If calibration and test episodes are exchangeable, the episode-level method gives $\Pr(\text{all 12 targets covered}) \ge 1-\alpha$ in finite samples \citep{vovk2005,lei2018}. This concerns the all-query event. The method does not target per-query coverage; per-query coverage is then at least $1-\alpha$ but in practice conservative (about 0.99 here). The quantile is finite only when $\lceil (K+1)(1-\alpha)\rceil \le K$, which requires $K \ge 9$ at 90\% and $K \ge 19$ at 95\%. The pooled-query method uses 12 dependent scores per episode, so the pooled scores are not exchangeable. It is not one of the two-layer procedures of \citet{dunn2023twolayer} and carries no stated finite-sample guarantee, so its empirical marginal coverage is reported.

Both properties are marginal over cards, episodes and queries. They do not ensure coverage for a particular family, query type or card. A Mondrian group label fixed in advance gives the same properties within each group, if episodes are exchangeable within it. The true family label meets this condition, but it is an oracle that an experimenter would not have. The taxon cut points are estimated from the calibration episodes and kept fixed under shift, so the taxon has no such guarantee.

The shifted conditions violate exchangeability by construction, so no guarantee holds for intervals calibrated in-distribution and applied to them. Recalibration restores exchangeability only with a matched set: fewer shots, harder card, both shifts with the family-D set at $n = 20$, and family E at $n = 100$. It does not hold for the unmatched comparison in the combined condition or for the family-E set applied at $n = 20$. With a matched set, only the episode-level variant carries the finite-sample guarantee; matched pooled-query coverage remains empirical. Weighted conformal prediction with estimated or clipped weights has no formal guarantee. Confidence intervals omit calibration-set variability. Each matched recalibration result in the main tables is a single 100-episode draw. Section~\ref{sec:res_draws} reports repeated draws from one 1000-episode pool per condition, each evaluated on the remaining pool episodes; the draws overlap and are conditional on that pool (Table~\ref{tab:guar}). For random splits of a fixed set of episodes, the expected allq of the episode-level method is exact conditional on that set; this does not describe independent simulated test sets.

%% file: methods_v8app.tex
\subsection{Bootstrap replicates}
\label{sec:bootB}

The least-squares agents were rerun with $B = 200$ bootstrap replicates instead of $B = 30$, with the same seeds. The draws are nested: the first 30 of the 200 replicates equal the original 30. Episodes, fits, calibration and test sets and conformal procedures are unchanged. In both runs the conformal scores and the bootstrap-sd interval of this comparison use $\max(s^{\mathrm{boot}}, 0.005)$. The bootstrap-sd interval of Sec.~\ref{sec:beyond}, Table~\ref{tab:beyond} and the graded family-E analysis uses $s^{\mathrm{boot}}$ without this floor. For LS-nominal at 90\% in the four original test conditions, four methods are compared: the interval from the bootstrap standard deviation, the percentile interval, pooled-query conformal with the bootstrap scale, and the episode-level method of Eq.~\eqref{eq:episode}. Each difference ($B = 200$ minus $B = 30$) in coverage and width has an episode-bootstrap 95\% confidence interval. The main tables keep $B = 30$.

\subsection{Weighted conformal prediction under fewer shots}
\label{sec:wcp}

Weighted split conformal prediction \citep{tibshirani2019} replaces the quantile of Eq.~\eqref{eq:quantile} with the $1-\alpha$ quantile of a weighted score distribution, in which a point mass at $+\infty$ carries the weight of the test point. The quantile is infinite when that mass exceeds $\alpha$. The guarantee assumes covariate shift with a known density ratio. Here the shift variable, the shot count, has disjoint support (100 in calibration, 20 in test), so the true ratio is undefined. Weights were therefore estimated from five fit-derived per-query features, without outcomes: the logarithms of $s^{\mathrm{boot}}$ and $s^{\Delta}$, the logit of the nominal prediction, the logarithm of the ensemble spread and the logarithm of the reduced chi-square of the nominal fit. The first two scale deterministically with the shot count, so the sets are expected to be nearly separable. The classifier is an L2-penalised logistic regression (penalty parameter 1, intercept not penalised) on features standardised within each training fold (zero mean, unit standard deviation), fitted with L-BFGS-B and cross-fitted over five episode folds; the fold assignment and the bootstrap resampling use fixed seeds.

Three variants are tested: query-level weights with pooled scores, episode-level weights (per-episode feature mean and standard deviation) with pooled scores, and episode-level weights with the score of Eq.~\eqref{eq:episode}. Each also has a version with weights clipped at their 95th percentile, which carries no guarantee. The analysis is exploratory and concerns these variants only. The comparison is matched recalibration. The combined condition serves as a stress test, compared with the unmatched fewer-shots set. The bootstrap scale is from $B = 30$, because the stored $B = 200$ outputs lack two fields this analysis needs.

\subsection{Calibration-set-size sweeps}
\label{sec:calsize}

For the language-model agents, existing outputs were resampled; no model was queried again. For each agent, $n_{\mathrm{cal}} \in \{5, 10, 15, 20, 25, 30, 40\}$ episodes were drawn without replacement from its usable calibration episodes (at most 40), 500 times per size, and evaluated on its fixed test set. Sizes above the pool are skipped. The fixed pool and test set make the spread an understatement and anchor the mean to the full-pool value.

For LS-nominal, 500 subsets per size $n_{\mathrm{cal}} \in \{5, 10, 15, 20, 30, 40, 60, 100, 300\}$ were drawn from the 300-episode pool and evaluated on the full 300-episode test sets, with the $B = 200$ scale. For pooled-query and episode-level intervals the sweep reports mean coverage, its 5th--95th percentile range, the fraction of draws below 0.88, mean width and allq.

\subsection{Family-conditional conformal and a label-free taxon}
\label{sec:mondrian}

For LS-nominal with the $B = 200$ scale, the family-conditional variant calibrates pooled-query and episode-level scores within each family, using the 100 calibration episodes per family. In the fewer-shots condition the family quantiles come either from the in-distribution set or from the fewer-shots recalibration set, about 33 episodes per family. For family D, the matched sets of Sec.~\ref{sec:matched} are used. This is matched recalibration, not a deployable family-conditional method, because it presupposes labelled family-D data.

The label-free variant uses $z$, the logarithm of the chi-square statistic of the nominal fit, which needs only the battery counts. The cut points are the terciles of $z$ on the calibration set, 3.576 and 4.337, and are not recomputed under shift. Each episode is assigned to the tercile that contains its $z$, and quantiles are computed within each tercile. The terciles track the families only in part. In the calibration set, 0.90 of family-B episodes fall in the upper tercile and 0.74 of family-A episodes in the lower one; family C spreads over all three (0.26, 0.64, 0.10).

\subsection{Matched recalibration sets}
\label{sec:matched}

Two 100-episode recalibration sets complete the matched design: family D at 20 shots, matched to the combined condition, and family E at 100 shots. For each, pooled-query and episode-level quantiles with the $B = 200$ scale are recomputed and evaluated on the 300 test episodes of the matching condition. The fewer-shots set remains the unmatched comparison for the combined condition. The family-E set is also applied at 20 shots, where it is unmatched. Table~\ref{tab:guar} separates the guarantees of all methods from the empirical results.

\begin{table}
\caption{Guarantees versus empirical results. Exch.: exchangeability of calibration and test episodes. Episode-level: one score per episode, the maximum over the 12 queries of the normalised score (Eq.~\eqref{eq:episode}); its guarantee concerns the event that all 12 queries are covered, not a per-query level. The two-layer procedures of \citet{dunn2023twolayer} were not run. All confidence intervals reflect test-set sampling only.}
\label{tab:guar}
\centering
\small
\begin{tabular}{p{0.19\textwidth}p{0.25\textwidth}p{0.26\textwidth}p{0.22\textwidth}}
\toprule
Method & What is guaranteed & Assumptions & How reported here \\
\midrule
Pooled-query & No stated finite-sample guarantee; not one of the procedures of \citet{dunn2023twolayer} & Exch.\ episodes; 12 dependent queries per episode & Empirical marginal coverage \\
Episode-level & $\Pr(\text{all 12 covered}) \ge 1-\alpha$ in finite samples (all-query event) & Exch.\ episodes; $K \ge 9$ at 90\% & allq and per-query coverage \\
Mondrian, known family & Episode-level guarantee within each family & Fixed, known family label (oracle); exch.\ within family & Per-family coverage, oracle \\
Estimated taxon & No finite-sample guarantee & Cut points estimated on calibration data, fixed under shift & Empirical coverage by family \\
Weighted & None (estimated or clipped weights) & Known density ratio, undefined here & Exploratory, $B=30$ \\
Matched recalibration & Episode-level variant: $\Pr(\text{all 12 covered}) \ge 1-\alpha$ for the matched distribution; pooled-query variant: none, empirical & Recalibration and test episodes exch. & Single 100-episode draws in main tables; 200 overlapping draws from one 1000-episode pool per condition, tested on the remaining pool episodes \\
\bottomrule
\end{tabular}
\end{table}

\subsection{A card family outside the fitted model classes}
\label{sec:beyond}

Families B--D add effects that $M_1$ or $M_2$ contain at least in part. Family E (Eq.~\eqref{eq:familyE}) adds effects that none of $M_0$, $M_1$, $M_2$ contains. It has 300 test episodes at 100 shots and 300 at 20 shots. For LS-nominal the test evaluates the bootstrap self-reported and percentile intervals, pooled-query and episode-level conformal intervals calibrated in-distribution or on the family-E set, and the taxon variant. For LS-ensemble it evaluates conformal intervals on the ensemble spread, calibrated on either set. The question is whether these intervals warn of an error that all classes share. Ensemble spread measures disagreement between classes and cannot respond to such an error if the classes agree. At its base strength family E is mild compared with family D; Sec.~\ref{sec:ext2} adds graded strengths. All strengths scale one hand-designed effect, which does not represent model-class errors in general.

\subsection{Repeated draws, graded strengths and diagnostics}
\label{sec:ext2}

These analyses use the $B=200$ scale and a 90\% target.

\paragraph{Repeated matched draws.} For family D at 100 and at 20 shots and for family E at 100 shots, a pool of 1000 further episodes was generated. From each pool, 200 subsets of $n \in \{20, 50, 100, 200\}$ episodes were drawn without replacement. Pooled-query and episode-level quantiles were computed on each subset and evaluated on the remaining $1000-n$ episodes of the same pool, so calibration and test episodes are disjoint within a draw and the test episodes change from draw to draw. A first version evaluated every draw on the fixed 300-episode test set of the matching condition; it is kept for comparison, because its spread excludes test sampling and its mean reflects that one test set. The whole pool also served as one calibration set, evaluated on the fixed test set. Draws from one pool overlap, and all come from one finite pool, so the results are conditional on that pool. The unmatched comparisons were rerun in the same pipeline.

\paragraph{Exchangeable splits.} To check the episode-level guarantee in distribution, the 300 calibration and 300 in-distribution test episodes (families A--C, 100 shots) were pooled and split at random 400 times, into 300 calibration and 300 test episodes, and into 100 and 500. Under random splitting of this fixed set the episodes are exchangeable, and with continuous scores the expected allq of the episode-level method over splits is $\lceil (K+1)(1-\alpha)\rceil/(K+1)$, 0.9003 for $K=300$ and 0.9010 for $K=100$. This expectation is conditional on the 600 pooled episodes.

\paragraph{Constant predictor.} As a width reference for the LS conditions, a constant predictor equal to the mean of all calibration outcomes (episodes by queries) was calibrated by split conformal prediction on the pooled absolute residuals, with intervals $\hat p \pm \hat q$ clipped to $[0,1]$. It uses the same calibration set as the bootstrap-scaled $M_0$ intervals: the 300 in-distribution episodes, the 1000-episode family-D pools at 100 and 20 shots, and the 100-episode matched family-E set of each strength. Confidence intervals, including that of the width ratio, use 2000 episode-bootstrap resamples shared by both methods.

\paragraph{Graded family E.} Family E was generated with the effect of Eq.~\eqref{eq:familyE} at strengths $\times 0.5$, $\times 2$, $\times 3$ and $\times 4$, with 300 test episodes and one matched 100-episode calibration set at 100 shots per strength; $\times 1$ is the family E of Sec.~\ref{sec:beyond}.

\paragraph{Spread versus error.} For LS-ensemble, the Spearman correlation between $s^{\mathrm{ens}}$ and the absolute error per query was computed with episode-bootstrap confidence intervals, together with the error within bins of $s^{\mathrm{ens}}$ whose edges are its in-distribution quintiles.

\paragraph{Sample-split taxon.} In 400 random splits of the calibration set into halves, the taxon cut points were set on one half and the within-tercile quantiles on the other.

\paragraph{Dependence and floor.} The one-way intraclass correlation ICC(1) of the normalised pooled-query scores within episodes measures their dependence. The floor on $s^{\mathrm{boot}}$ was set to 0.001, 0.005, 0.02 and 0.05 for pooled-query conformal intervals.

\subsection{Use of AI tools in the research process}
\label{sec:aitools}

The language-model agents of Sec.~\ref{sec:methods} are subjects of this study, not research tools. The research idea, the study design and the prompts of Appendix~\ref{app:prompts} are the authors'. The code (the QLB-mini simulator, the agents and the analysis and plotting code) was written with AI assistance, mainly Claude Opus~5.5 (Anthropic, \texttt{claude-opus-5-5}), under the authors' direction. Claude Opus~5.5 also proposed the designs of the analyses of Secs.~\ref{sec:bootB}--\ref{sec:calsize}, drafted and revised the manuscript text under the same direction, and produced referee-style reviews. GPT-5.5 (OpenAI) and DeepSeek-reasoner (\texttt{deepseek-reasoner}) reviewed the code and the text and checked numbers against the code outputs; their comments were applied or rejected. Grok Bot, an AI assistant, orchestrated the runs on a local computer, assembled the result files and the LaTeX source, and kept the logs. All reported numbers were produced by executed Python code with fixed seeds. The authors verified the results and checked the text. Review found one mislabelled method: a conformalised percentile-bootstrap interval had been described as the episode-level method. This is corrected here. The authors checked the research idea, the design, the prompts and the agreement of reported results with the code outputs. The extension analyses of Secs.~\ref{sec:bootB}--\ref{sec:ext2} were designed after the first results had been seen, following referee-style review, and were not pre-registered. The final revision (the cross-check against the public cards, family F, the added methods, the prompt without hints, the Opus~5.5 condition and the restructuring of the main text) followed seven points of an outside referee. Claude Opus~5.5 drafted the restructured main text from the earlier text and a digest of the new results, GPT-5.5 and DeepSeek-reasoner reviewed it, and a script checked that every number in the new text occurs in the digest or in the earlier text. These additions were designed after the referee's report and were not pre-registered.

%% file: results_app_v7.tex
\section{Extended results from the first analysis rounds}\label{sec:results}

All coverages are per-query coverages of the reference outcome probability $P(+)$ at the 12 held-out settings, at a 90\% target unless stated otherwise. Brackets give episode-bootstrap 95\% confidence intervals. These intervals reflect test-set sampling only, not the choice of calibration set. ``allq'' is the fraction of test episodes in which all 12 queries are covered. Conformal coverages are empirical marginal coverages on QLB-mini. Only the episode-level method, including its group-conditional versions with known group labels, carries a finite-sample guarantee. It covers the event that all 12 queries of an episode are covered, under episode exchangeability; it is an all-query guarantee, not a guarantee at the per-query target level. Pooled-query coverage has no exact guarantee, because the 12 scores of an episode share that episode's noise, so the pooled scores are not exchangeable across episodes and queries. True-family Mondrian results are oracles, valid for fixed known groups; the estimated taxon has no guarantee. Matched recalibration results in the main tables are single 100-episode draws; only their episode-level form has a guarantee, and pooled-query matched coverage is empirical. Sec.~\ref{sec:res_draws} gives their distribution over repeated draws (Table~\ref{tab:guar}). Least-squares (LS) agents use 300 test episodes per condition. Language-model agents use 40 per condition and were not run on the combined shift.

\subsection{Self-reported intervals under-cover}

\begin{figure}
\centering
\includegraphics[width=\textwidth]{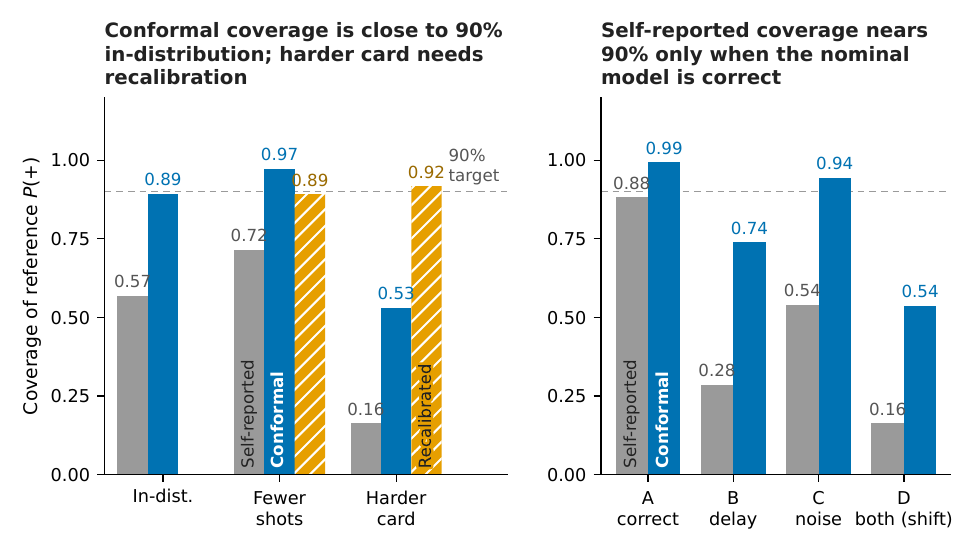}
\caption{Conformal calibration brings LS-nominal coverage close to the 90\% target in-distribution, but not under the harder-card shift. (a)~Coverage of 90\% intervals per test condition: self-reported delta-method (grey), pooled-query conformal with bootstrap scale ($B=30$) calibrated on 300 in-distribution episodes (blue), and recalibrated on 100 episodes from the shifted condition (orange; fewer shots and harder card). (b)~Coverage by card family (A--C in-distribution, 100 test episodes each; D: 300 harder-card episodes) for self-reported and constant-width conformal intervals. Dashed line: 90\% target.}
\label{fig:coverage}
\end{figure}

Table~\ref{tab:ls} and Fig.~\ref{fig:coverage}(a) summarise the LS agents. In-distribution, the delta-method intervals of LS-nominal, with the scale floored at 0.005 ($\max(s^{\Delta},0.005)$), cover 0.57 $[0.54,0.61]$ (allq 0.207) at a mean width of 0.05. Without the floor they cover 0.547 $[0.512,0.583]$ (allq 0.190, width 0.044). The self-reported bootstrap-sd interval covers 0.557 without and 0.578 with the same floor ($B=200$; Sec.~\ref{sec:res_bootB}). The percentile bootstrap interval covers 0.51 $[0.47,0.54]$.

The under-coverage is consistent with model misspecification. The nominal model contains neither delay nor detuning noise, so it is wrong for families B and C even in-distribution. By family (Table~\ref{tab:fam}), delta-method coverage is 0.88 on family A, where the nominal model is correct, 0.54 on C and 0.28 on B. The covariance and the bootstrap describe the scatter of the fit under the assumed model, not its bias. On family D, coverage falls to 0.16 $[0.15,0.17]$ for the delta method and 0.15 for the percentile interval.

With fewer shots ($n=20$), delta-method coverage rises to 0.72 and the width doubles to 0.10. The statistical error grows relative to the fixed bias. The pattern holds at other levels (Table~\ref{tab:levels}): in-distribution, the delta-method intervals cover 0.49 at 80\% and 0.62 at 95\%.

\subsection{Conformal calibration in-distribution}

\begin{figure}
\centering
\includegraphics[width=\textwidth]{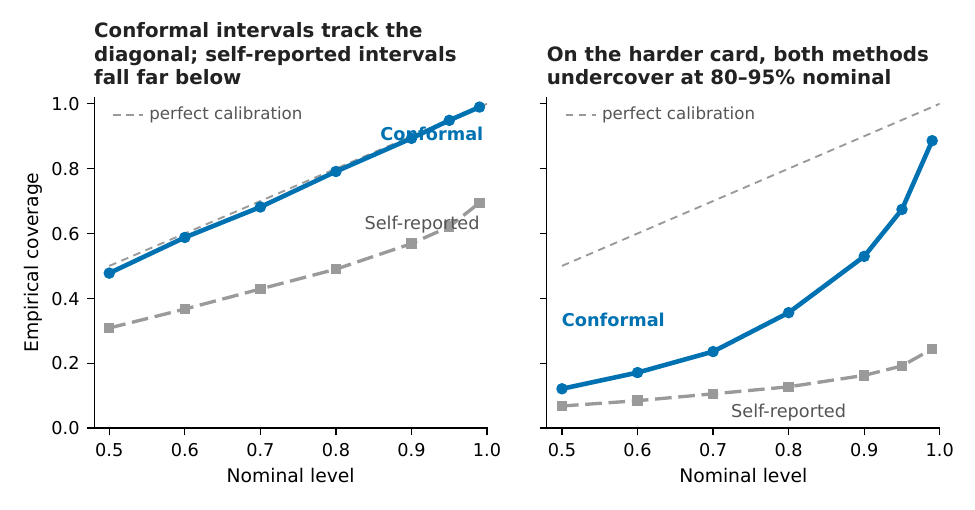}
\caption{Conformal coverage is close to nominal in-distribution but not on the harder card. Empirical versus nominal coverage (levels 0.5 to 0.99) for LS-nominal: delta-method self-reported intervals (grey) and pooled-query conformal intervals with bootstrap scale ($B=30$, blue). Left: in-distribution. Right: family D. 300 test episodes per condition. Diagonal: perfect calibration.}
\label{fig:reliability}
\end{figure}

Split conformal calibration on 300 episodes from families A--C \citep{lei2018} brings empirical marginal coverage close to the target. The delta-scaled score gives 0.90 $[0.88,0.91]$, the bootstrap-scaled score 0.89 $[0.87,0.91]$ and the constant score 0.89 $[0.88,0.91]$. Mean width grows from 0.05 to 0.18 for the scaled scores and to 0.16 for the constant score. The bootstrap-scaled intervals cover 0.79 at 80\% and 0.95 at 95\% (Fig.~\ref{fig:reliability}, left).

This coverage is marginal. With the bootstrap-scaled score only 0.56 of episodes have all 12 queries covered. By family, the constant-score intervals cover 0.99 on A, 0.94 on C and 0.74 on B (Table~\ref{tab:fam}). They are too wide where the nominal model is right and too narrow where the delay is left out. Section~\ref{sec:res_family} tests family-conditional calibration.

\subsection{Calibration under shift}

Both shifts break exchangeability between calibration and test episodes by construction. They push coverage in opposite directions.

\paragraph{Harder card family.} On family D, conformal coverage falls to 0.53--0.55 for the delta-scaled, bootstrap-scaled and constant scores. The point RMSE of the nominal fit rises from 0.059 to 0.159. Coverage stays below nominal at every level (Fig.~\ref{fig:reliability}, right) and reaches 0.67 at 95\%.

\paragraph{Fewer shots.} Both scaled scores over-cover, at 0.97 $[0.97,0.98]$, with widths of 0.37 (delta scale) and 0.36 (bootstrap scale). The scale $s$ grows with the noise of the fit. The quantile of $|y-\hat p|/s$, however, was set on $n=100$ data, where bias dominated. The constant score keeps its width of 0.16 and covers 0.87 $[0.85,0.89]$.

\paragraph{Both shifts.} The two effects partly offset. The bootstrap-scaled intervals cover 0.81 $[0.79,0.82]$ at width 0.39. The constant score covers 0.54. The self-reported delta-method intervals, without calibration, cover 0.32; conformal intervals with the delta-method scale cover 0.82.

\subsection{Recalibration with a shifted set}

Table~\ref{tab:recal} recomputes the conformal quantile on 100 labelled episodes drawn from the same distribution as the test set. With fewer shots, the bootstrap-scaled intervals then cover 0.89 $[0.88,0.91]$, and their width falls from 0.36 to 0.19. On family D they cover 0.917 $[0.906,0.927]$ ($B=30$)\footnote{This is the stored confidence interval; a recomputation with the same code gives $[0.907,0.926]$. The episode-bootstrap resampling seeds were not fixed across runs, so confidence intervals can differ in the third decimal.}, but the width rises from 0.19 to 0.552. With $B=200$ (Sec.~\ref{sec:res_family}) the same set and code give 0.912 $[0.901,0.921]$ at width 0.541; the difference is due to the number of replicates only. Over repeated 100-episode draws from a larger pool, each tested on the remaining pool episodes, the mean is 0.899 (Sec.~\ref{sec:res_draws}). These intervals are low-informative about $P(+)$, about 0.63 times the width of a constant predictor's conformal interval (Sec.~\ref{sec:res_const}), because the nominal model cannot represent family D.

For the combined condition, the recalibration set of the fewer-shots condition (families A--C at 20 shots) does not match the test distribution. At $B=200$ it gives 0.547 $[0.528,0.566]$ (0.546 at $B=30$), below the 0.808 of in-distribution calibration. Matched 100-episode sets from family D at 20 shots give mean coverage 0.900 over repeated draws with independent test episodes (Secs.~\ref{sec:res_combined} and~\ref{sec:res_draws}).

To see how many shifted episodes recalibration needs, we drew random subsets of the 100 recalibration episodes (200 draws per size; constant score; $B=30$). In both matched conditions, mean coverage stays near 0.90 at every size from 10 to 100 episodes. The spread across draws is large at small sizes. Its standard deviation is 0.038, 0.024 and 0.015 with 10, 25 and 50 episodes for fewer shots, and 0.027, 0.017 and 0.009 on family D; a rerun reproduces these values exactly. All draws share one 100-episode pool and one test set, so this spread understates the variability of a fresh set. Section~\ref{sec:res_draws} repeats the analysis with 1000-episode pools.

\subsection{Episode-level simultaneous coverage}
\label{sec:res_eplevel}

The episode-level method of Eq.~\eqref{eq:episode} targets allq. In-distribution it covers all 12 queries in 0.87 of episodes, with per-query coverage 0.99 and width 0.42; the pooled intervals have width 0.18. With fewer shots it over-covers (allq 0.98, width 0.68). On family D, allq falls to 0.22, although per-query coverage is 0.86 at width 0.45. A few large residuals per episode are enough to break simultaneous coverage. In the combined condition allq is 0.74.

The in-distribution allq of 0.867 lies below 0.90, the level that the guarantee gives in expectation. It comes from one 300-episode test set. To check it, we pooled the 300 calibration and 300 in-distribution test episodes, which share one distribution, and split them at random 400 times ($B=200$ scale). With 300 calibration and 300 test episodes, mean allq is 0.9025 against the exact expectation 0.9003 under exchangeable splitting without ties, $\lceil (K+1)(1-\alpha)\rceil/(K+1)$; with 100 and 500 it is 0.9034 against 0.9010. The differences are $+1.8$ and $+1.5$ Monte Carlo standard errors. The split-to-split standard deviation of allq is 0.0244 and 0.0311, 40.7\% and 44.3\% of splits fall below 0.90, and the 5th percentile with 300 test episodes is 0.860. The single value of 0.867 is therefore consistent with the guarantee. In the repeated matched draws with independent test episodes (Sec.~\ref{sec:res_draws}), mean allq is 0.898 to 0.912 against exact expectations of 0.9005 to 0.9048. These expectations apply to random splits of a fixed set, conditional on that set, not to independently simulated test sets. The pooled-query intervals have mean allq 0.585 and 0.583 in the same splits and no such guarantee.

\subsection{Ensembles and richer model classes}

LS-ensemble averages three model classes. Its RMSE is 0.034 in-distribution and 0.091 on family D, against 0.059 and 0.159 for LS-nominal. The richest class, $M_2$, reaches 0.025 and 0.030.

As a self-reported interval, the ensemble spread covers 0.69 $[0.66,0.72]$ in-distribution at width 0.06. It covers 0.50 with fewer shots and 0.84 on family D, at width 0.19, where the classes disagree more. Conformal calibration on the spread gives 0.89 $[0.87,0.91]$ in-distribution at width 0.12. Under shift it behaves opposite to the bootstrap scale. It over-covers on family D (0.98 $[0.98,0.99]$, width 0.36) and under-covers with fewer shots (0.74 $[0.71,0.76]$). The spread measures disagreement between classes, not the shot noise of each fit. In the combined condition, coverage is 0.89. Section~\ref{sec:res_beyond} gives a case in which the classes agree and the spread fails.

Table~\ref{tab:models} places constant-width conformal intervals around each class. In-distribution all reach 0.89--0.91, and the width falls from 0.16 for $M_0$ to 0.08 for $M_2$. On family D, $M_0$ and $M_1$ cover 0.54 and 0.52, and $M_2$ covers 0.86. $M_2$ contains the delay and a quasi-static form of the detuning noise injected into family D, so its recovery is partly by construction. $M_2$ is not a free fix: it covers 0.74 with fewer shots and 0.64 in the combined condition.

\subsection{Language-model agents}

\begin{figure}
\centering
\includegraphics[width=\textwidth]{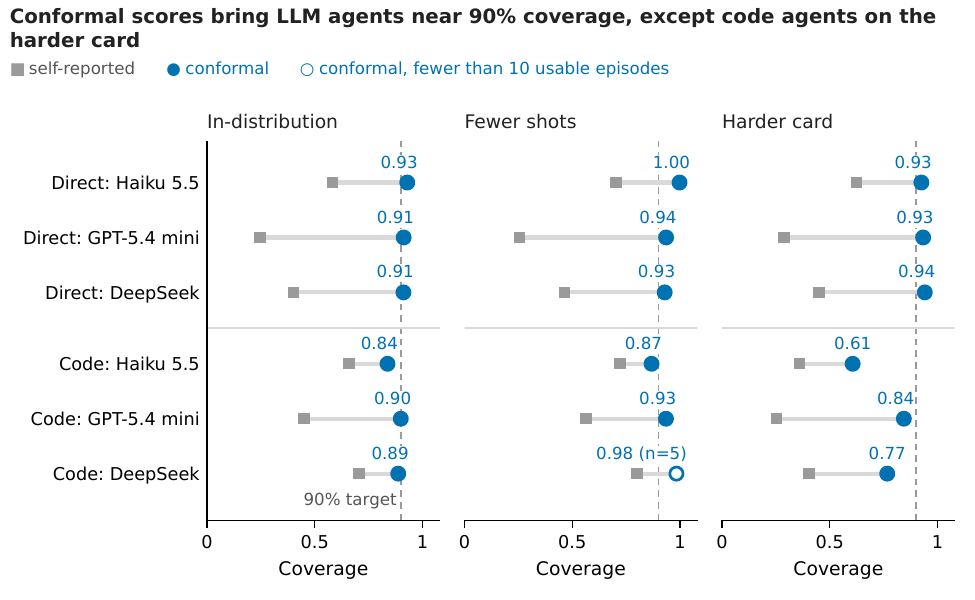}
\caption{Exploratory: conformal coverage of language-model agents, conditional on usable outputs; code agents lose coverage on the harder card. Coverage of 90\% intervals for direct analysts and code agents (Haiku 5.5, GPT-5.4 mini, DeepSeek) in-distribution, with fewer shots and on the harder card. Grey: self-reported. Blue: conformal, normalised score. Hollow markers: fewer than 10 usable test episodes. Failed episodes are excluded (usable counts in Table~\ref{tab:llm}). Dashed line: 90\% target.}
\label{fig:llmcov}
\end{figure}

\begin{figure}
\centering
\includegraphics[width=0.52\textwidth]{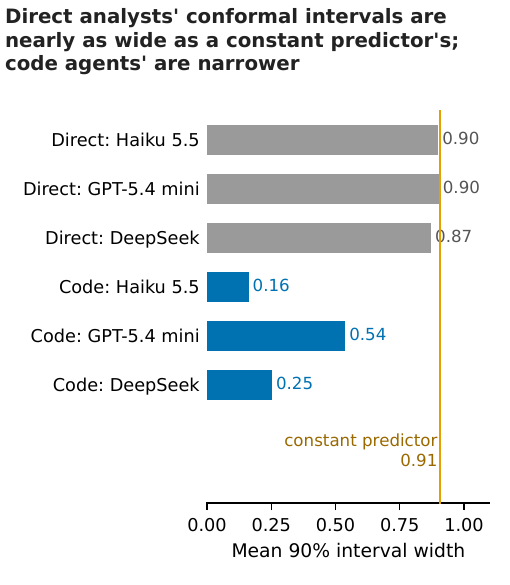}
\caption{Direct analysts' conformal intervals (0.87 to 0.90) are about as wide as those of a constant predictor (0.91); code agents' intervals are narrower (0.16 to 0.54; Code-mini 0.54). Mean in-distribution width of 90\% conformal intervals (normalised score). Orange line: a constant predictor (the mean calibration target) with a constant-width conformal interval, width 0.91. 40 test episodes per condition; 17 usable for Code-deepseek.}
\label{fig:llmwidth}
\end{figure}

Table~\ref{tab:llm} and Figs.~\ref{fig:llmcov} and~\ref{fig:llmwidth} report the language-model agents. This analysis is exploratory. The models are small. Usable calibration pools range from 11 (Code-deepseek) to 40 episodes and usable test counts from 5 to 40 (Table~\ref{tab:llm}), so confidence intervals are several times wider than for the LS agents; cells with fewer than 10 usable episodes are not interpreted. At the same sample size, LS-nominal with normalised-score conformal intervals covers 0.86 $[0.79,0.91]$ in-distribution. Episodes without a usable output are excluded from the coverage columns, so those coverages are conditional on success. Coverage with failures counted as misses is given below. An attempt with Sonnet was dropped (Sec.~\ref{sec:discussion_main}).

\paragraph{Direct analysts.} Without tools, the models make large point errors. In-distribution RMSE is 0.285 (Haiku), 0.407 (GPT mini) and 0.312 (DeepSeek), against 0.059 for LS-nominal. Their own 90\% intervals cover 0.58, 0.25 and 0.40. Normalised conformal intervals cover 0.91--0.93 in-distribution and 0.93--0.94 on family D, at widths of 0.87--0.90. A constant predictor equal to the mean calibration target, with a constant-width conformal interval from the same 40 calibration episodes, covers 0.89, 0.89 and 0.98 in the three conditions at width 0.91. The direct analysts' intervals are marginally calibrated but nearly as wide as this trivial baseline.

\paragraph{Code agents.} Agents that write a fitting script have lower point errors. In-distribution RMSE is 0.101 (Code-haiku), 0.164 (Code-mini) and 0.069 (Code-deepseek, 17 usable episodes). The own intervals of the three base agents cover 0.45--0.71 in-distribution (0.45--0.77 with the repeat generations r1 and r2). Normalised conformal intervals cover 0.84--0.90 in-distribution at widths of 0.16--0.54. The interval for Code-haiku, 0.84 $[0.75,0.91]$, includes the target. On family D, coverage drops to 0.61--0.84, as for the LS agents.

Code-haiku-r1 and -r2 are two repeat generations without a repair round; their scripts ran for 103 and 102 of 160 episodes. Their in-distribution RMSE is 0.054 and 0.056, and their conformal coverage is 0.92 and 0.87 at widths of 0.20 and 0.19. Code-haiku-ens3 averages the three Haiku runs, needs at least two usable runs, and uses their spread as its interval. That spread covers only 0.47, so run-to-run variation understates the error. After conformal calibration it covers 0.87 at width 0.22, and 0.65 on family D.

\paragraph{Failures.} Each code agent wrote one script per episode for 160 episodes (40 calibration and 40 per test condition). Usable output came from 153 (Code-haiku), 151 (Code-mini) and 53 (Code-deepseek) episodes, including 38, 36 and 11 calibration episodes. Code-deepseek lost many runs to the CPU limit and had no repair round. Its test results rest on 17, 5 and 20 episodes. Counting each failed episode as a miss lowers in-distribution conformal coverage to 0.82 for Code-haiku, 0.85 for Code-mini and 0.38 for Code-deepseek, and to 0.53 and 0.50 for the two repeat Haiku generations. Repair rules differ between agents, and the confidence intervals of the code agents overlap. We therefore do not rank the models.

\input{results_v3_app_v7.tex}

\input{tables.tex}

%% file: results_v3_app_v7.tex
\subsection{Family-conditional coverage}
\label{sec:res_family}

Coverage under pooled calibration is uneven across families, so we tested two Mondrian variants of split conformal prediction. Each computes the quantile of Eq.~\eqref{eq:quantile} separately within a category, from the calibration episodes of that category only, and applies it to test episodes of the same category. The family-conditional variant uses the true family label, which a real experiment would not supply, whereas the estimated-taxon variant needs no label. Its categories are terciles of the logarithm of the chi-square of the nominal fit, with cut points (3.576 and 4.337) set on the calibration set. Both variants use the bootstrap scale at $B=200$. Family D is absent from the calibration set. For D we therefore report matched recalibration on one 100-episode family-D set, which presupposes labelled D data and is not a deployable family-conditional method. Table~\ref{tab:family} and Fig.~\ref{fig:family} give the results.

In-distribution, pooled calibration covers 1.000 on A, 0.756 $[0.719,0.792]$ on B and 0.926 on C, at widths of 0.17 to 0.18. Family-conditional calibration, with about 100 calibration episodes per family, gives 0.897, 0.901 and 0.878. The widths now differ by a factor of six: 0.045 on A, 0.282 on B and 0.137 on C. Each interval tracks the size of the model error in its family, and the episode-level score shows the same pattern. Its allq on A, B and C is 1.000, 0.730 and 0.870 with pooled calibration, and 0.890, 0.850 and 0.870 with family-conditional calibration. These are oracle results; under exchangeability within each fixed, known family, the episode-level variant has a finite-sample guarantee for allq per family.

Even with known labels, the shot shift remains. Calibrated in-distribution and applied with fewer shots, family-conditional intervals cover 0.889, 0.984 and 0.966. With a 20-shot calibration set of about 33 episodes per family they cover 0.847 $[0.812,0.882]$, 0.890 and 0.896. On family D, matched recalibration on one labelled family-D set gives 0.912 $[0.901,0.921]$ at width 0.541, against 0.529 at width 0.189 for pooled calibration. This is a single draw; over repeated 100-episode draws with independent test episodes the mean is 0.899 (Sec.~\ref{sec:res_draws}). With the episode-level score, allq on D rises from 0.213 to 0.903 at width 0.822.

The estimated taxon partly recovers the family. In the in-distribution test set, 0.73 of family-A episodes fall in the lowest tercile and 0.88 of family-B episodes in the highest. Per-family coverage is 0.958 on A, 0.886 $[0.861,0.909]$ on B and 0.805 $[0.771,0.838]$ on C. That is an improvement over pooled calibration on B, but worse on C. Because the cut points are estimated on the calibration data, the taxon has no exact guarantee even within its categories, and none within families. Every family-D episode at 100 shots falls in the highest tercile. Its intervals are then calibrated on in-distribution episodes, mostly from family B, and cover 0.714 $[0.696,0.732]$. At 20 shots on family D they cover 0.746, below the 0.808 of pooled calibration. Without matched family-D data, the taxon does not repair the harder-card shift.

Splitting the calibration sample does not change this picture. With cut points set on one half of the calibration episodes and within-tercile quantiles on the other, over 400 random splits (mean cut points 3.577 and 4.307, SD 0.036 and 0.106), mean coverage $\pm$ SD across splits is $0.887 \pm 0.009$ in-distribution, with $0.957 \pm 0.012$ on A, $0.892 \pm 0.015$ on B and $0.811 \pm 0.012$ on C, against 0.883, 0.958, 0.886 and 0.805 without splitting. On family D it is $0.724 \pm 0.024$ at 100 shots and $0.762 \pm 0.025$ at 20 shots (0.714 and 0.746 without splitting), $0.881 \pm 0.011$ with fewer shots (0.879) and $0.805 \pm 0.013$ on family E (0.803). Sample splitting changes coverage by at most 0.016, on family D at 20 shots (0.762 against 0.746), and the label-free taxon remains unreliable. Taxon membership also moves under shift. With sample-split cut points (means over splits), the in-distribution test shares of the three terciles are 0.341, 0.317 and 0.342, all family-D episodes at 100 shots fall in the third, family D at 20 shots splits 0.021, 0.660 and 0.318, and family E 0.127, 0.666 and 0.207. With the fixed cut points, family D at 20 shots splits 0.017, 0.720 and 0.263, and family E 0.130, 0.680 and 0.190.

\begin{table}
\caption{Coverage by family for LS-nominal, pooled-query conformal with bootstrap scale ($B=200$), 90\% target. Pooled: one quantile from the 300-episode calibration set. Mondrian: one quantile per family with the true family label known, an oracle. For D the column is matched recalibration on one 100-episode family-D set at the test shot count, which presupposes labelled D data. Taxon: one quantile per tercile of the log chi-square of the nominal fit, calibrated on the 300-episode set. A--C: in-distribution test, 100 episodes each. D: 300 test episodes per condition.}
\label{tab:family}
\centering
\small
\setlength{\tabcolsep}{4pt}
\begin{tabular}{lcccccc}
\toprule
 & \multicolumn{2}{c}{Pooled} & \multicolumn{2}{c}{Mondrian (oracle) / matched (D)} & \multicolumn{2}{c}{Taxon} \\
Family & Coverage [95\% CI] & Width & Coverage [95\% CI] & Width & Coverage [95\% CI] & Width \\
\midrule
A & 1.000 $[1.000,1.000]$ & 0.168 & 0.897 $[0.865,0.928]$ & 0.045 & 0.958 $[0.938,0.978]$ & 0.070 \\
B & 0.756 $[0.719,0.792]$ & 0.179 & 0.901 $[0.878,0.922]$ & 0.282 & 0.886 $[0.861,0.909]$ & 0.269 \\
C & 0.926 $[0.904,0.945]$ & 0.175 & 0.878 $[0.852,0.901]$ & 0.137 & 0.805 $[0.771,0.838]$ & 0.120 \\
A--C & 0.894 $[0.876,0.912]$ & 0.174 & 0.892 $[0.877,0.906]$ & 0.155 & 0.883 $[0.866,0.899]$ & 0.153 \\
D, 100 shots & 0.529 $[0.508,0.550]$ & 0.189 & 0.912 $[0.901,0.921]$ & 0.541 & 0.714 $[0.696,0.732]$ & 0.304 \\
D, 20 shots & 0.808 $[0.793,0.822]$ & 0.381 & 0.875 $[0.863,0.887]$ & 0.465 & 0.746 $[0.727,0.765]$ & 0.349 \\
\bottomrule
\end{tabular}
\end{table}

Figure~\ref{fig:family} in the main text shows these results.

\subsection{Matched recalibration for the combined shift}
\label{sec:res_combined}

We drew 100 episodes from family D at 20 shots, the distribution of the combined test condition, and recalibrated on them. Pooled-query coverage with the bootstrap scale is then 0.875 $[0.863,0.887]$ at width 0.465, against 0.808 at width 0.381 with in-distribution calibration. In the same $B=200$ pipeline, the unmatched fewer-shots set (families A--C at 20 shots) gives 0.547 $[0.528,0.566]$ at width 0.201 (0.546 at $B=30$). Over 200 draws of 100 matched episodes from a 1000-episode pool of family D at 20 shots, each tested on the remaining 900 episodes, mean coverage is 0.900 (Sec.~\ref{sec:res_draws}), against 0.547 for the unmatched set; on the fixed 300-episode test set the same design gave 0.896. This is consistent with the family mismatch driving the earlier failure. The first matched set, 0.875 $[0.863,0.887]$, lies below the 5th percentile of the draw distribution (0.885 with independent test episodes, 0.883 on the fixed test set); its confidence interval reflects test sampling only. The episode-level score, which has a guarantee under exchangeability, gives per-query coverage 0.992 $[0.989,0.994]$ and allq 0.907 at width 0.814 with the matched set.

\subsection{Repeated matched-recalibration draws}
\label{sec:res_draws}

\begin{figure}
\centering
\includegraphics[width=\textwidth]{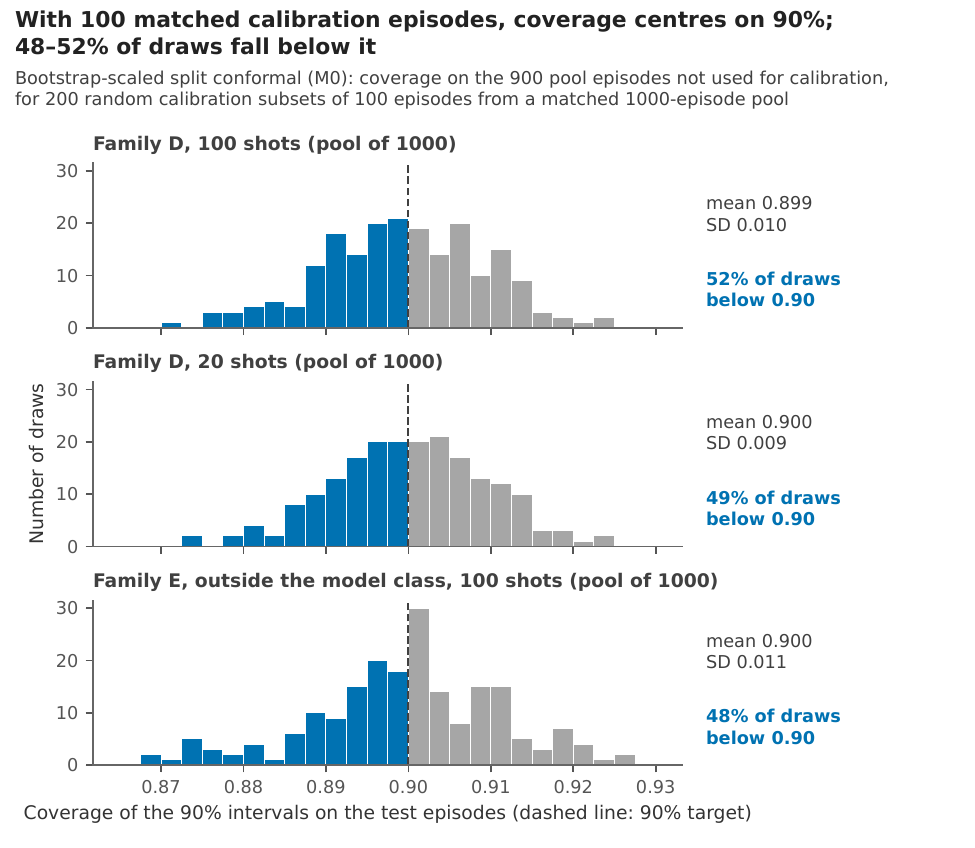}
\caption{Matched recalibration centres pooled-query coverage on the 90\% target when each draw is tested on its own episodes, and the spread of single draws shrinks with $n$. Mean (line) and 5th--95th percentile band of coverage against calibration size $n$ (20 to 200) over 200 draws from 1000-episode matched pools, for family D at 100 and 20 shots and family E at 100 shots; LS-nominal, pooled-query conformal with bootstrap scale ($B=200$). Each draw is tested on the $1000-n$ pool episodes not used for its calibration. Draws overlap and come from one pool per condition, so results are conditional on that pool. Dashed line: 90\% target.}
\label{fig:draws}
\end{figure}

The matched results above, and the 0.900 for family E (Sec.~\ref{sec:res_beyond}), come from single 100-episode sets. To see how much they vary, we drew 200 subsets of $n$ episodes from 1000-episode pools for family D at 100 shots, family D at 20 shots and family E at 100 shots, and recalibrated pooled-query conformal intervals with the bootstrap scale ($B=200$, method $M_0$) on each. Each draw was evaluated on the remaining $1000-n$ episodes of the same pool, so calibration and test episodes are disjoint within a draw and the test episodes change from draw to draw (Table~\ref{tab:draws}, Fig.~\ref{fig:draws}). At $n=100$, mean coverage is 0.899, 0.900 and 0.900, with standard deviations of 0.0098, 0.0094 and 0.0114, and 52.5\%, 49\% and 48\% of draws fall below 0.90. Across all sizes and pools the mean lies between 0.898 and 0.902, and 44\% to 55.5\% of draws fall below 0.90. The standard deviation is 0.020 to 0.024 at $n=20$ and 0.009 to 0.011 at $n=100$. Below 0.88 fall 12.5\% to 23\% of draws at $n=20$ and 2\% to 6.5\% at $n=100$. A single 100-episode matched set therefore gives coverage within about $\pm 0.02$ of 0.90 (5th to 95th percentiles 0.876 to 0.919). The single sets used earlier (0.912 for D at 100 shots, 0.875 for D at 20 shots, 0.900 for E) were evaluated on fixed 300-episode test sets.

An earlier version of this analysis evaluated every draw on the fixed 300-episode test set of the matching condition. It gave mean coverage 0.895, 0.896 and 0.888 at $n=100$, with 65.5\%, 68.5\% and 86\% of draws below 0.90 (last column of Table~\ref{tab:draws}). So the earlier reading, that matched recalibration centres slightly below the target, came from that test set, within this one simulated pool. Calibrating on the whole pool and testing on the fixed sets gives 0.895, 0.896 and 0.886. The episode-level method keeps per-query coverage near 0.99 at every size; its allq is discussed in Sec.~\ref{sec:res_eplevel}. Without matched data, the fixed-test pipeline gives 0.529 on family D with in-distribution calibration; at 20 shots it gives 0.808 with in-distribution calibration and 0.547 with the fewer-shots set; on family E it gives 0.878.

Since all draws come from one finite pool per condition, the results are conditional on that pool. Draws overlap within a pool, so their standard deviation may understate the variability across fully independent calibration sets. In this simulator, matched recalibration brings mean coverage to about 0.90; how informative the resulting intervals are is examined in Sec.~\ref{sec:res_const}.

\begin{table}
\caption{Repeated matched recalibration draws with independent test episodes. LS-nominal, pooled-query conformal with bootstrap scale ($B=200$), 90\% target. Each row: 200 draws of $n$ calibration episodes from a 1000-episode pool of the matching condition, each evaluated on the remaining $1000-n$ episodes of that pool. SD: standard deviation across draws; P5, P95: 5th and 95th percentiles; $<0.90$, $<0.88$: fraction of draws below. Fixed test: mean coverage of the same design evaluated on the fixed 300-episode test set of the condition (earlier analysis). Ep.: episode-level method at $n=100$, per-query coverage. Draws overlap and come from one pool per condition, so results are conditional on that pool and SD may understate the variability of independent sets.}
\label{tab:draws}
\centering
\small
\setlength{\tabcolsep}{4pt}
\begin{tabular}{llcccccccc}
\toprule
Condition & $n$ & Mean & SD & P5 & P95 & $<0.90$ & $<0.88$ & Width & Fixed test \\
\midrule
D, 100 shots & 20 & 0.902 & 0.0220 & 0.865 & 0.932 & 0.445 & 0.125 & 0.513 & 0.891 \\
 & 50 & 0.902 & 0.0131 & 0.882 & 0.924 & 0.440 & 0.040 & 0.512 & 0.894 \\
 & 100 & 0.899 & 0.0098 & 0.881 & 0.914 & 0.525 & 0.035 & 0.507 & 0.895 \\
 & 200 & 0.901 & 0.0078 & 0.887 & 0.914 & 0.445 & 0.000 & 0.509 & 0.896 \\
 & 100, ep. & 0.991 & 0.0028 & 0.987 & 0.995 & 0.000 & 0.000 & 0.800 & 0.990 \\
\midrule
D, 20 shots & 20 & 0.901 & 0.0195 & 0.868 & 0.930 & 0.485 & 0.130 & 0.509 & 0.895 \\
 & 50 & 0.901 & 0.0146 & 0.878 & 0.925 & 0.440 & 0.090 & 0.507 & 0.896 \\
 & 100 & 0.900 & 0.0094 & 0.885 & 0.914 & 0.490 & 0.020 & 0.505 & 0.896 \\
 & 200 & 0.900 & 0.0078 & 0.888 & 0.913 & 0.470 & 0.005 & 0.505 & 0.896 \\
 & 100, ep. & 0.991 & 0.0029 & 0.986 & 0.996 & 0.000 & 0.000 & 0.815 & 0.992 \\
\midrule
E, 100 shots & 20 & 0.898 & 0.0236 & 0.858 & 0.937 & 0.555 & 0.230 & 0.184 & 0.887 \\
 & 50 & 0.901 & 0.0156 & 0.875 & 0.928 & 0.460 & 0.105 & 0.185 & 0.888 \\
 & 100 & 0.900 & 0.0114 & 0.876 & 0.919 & 0.480 & 0.065 & 0.183 & 0.888 \\
 & 200 & 0.899 & 0.0078 & 0.888 & 0.911 & 0.535 & 0.015 & 0.182 & 0.886 \\
 & 100, ep. & 0.991 & 0.0032 & 0.986 & 0.996 & 0.000 & 0.000 & 0.414 & 0.988 \\
\bottomrule
\end{tabular}
\end{table}

\subsection{An effect outside the fitted model classes}
\label{sec:res_beyond}

\begin{figure}
\centering
\includegraphics[width=\textwidth]{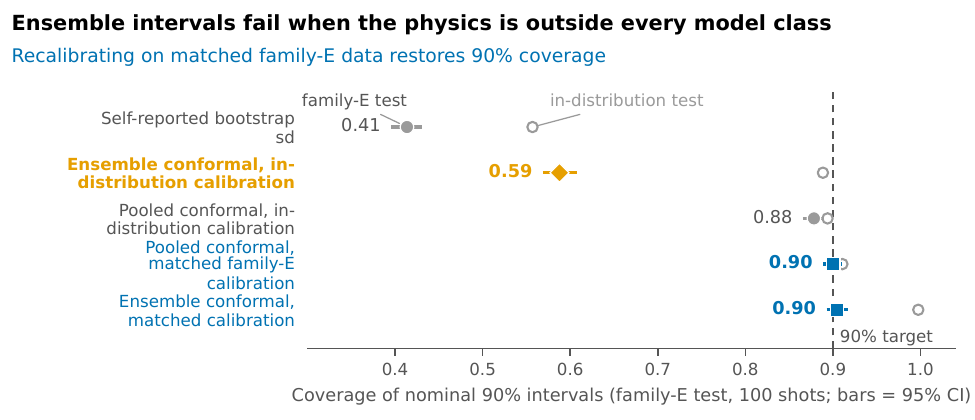}
\caption{On family E at base strength, ensemble-spread conformal intervals calibrated in-distribution lose coverage (0.588); bootstrap-scaled conformal intervals cover 0.878 $[0.866,0.890]$, slightly below the target. Coverage of 90\% intervals on family E (100 shots, 300 test episodes) for each interval method, calibrated in-distribution or on matched family-E data. Bootstrap scale at $B=200$; ensemble methods use the LS-ensemble spread. Dashed line: 90\% target.}
\label{fig:beyond}
\end{figure}

The effects of families B--D lie within $M_1$ or $M_2$, apart from the finite noise correlation time. Family E adds effects that none of $M_0$, $M_1$ and $M_2$ contains. Its detuning depends on the drive, $\delta_{\mathrm{eff}} = \delta + \chi(u^2+v^2)$ with $\chi \in [0.10, 0.30]$, a shift similar to an AC Stark shift. Its drive is nonlinear, $u_{\mathrm{eff}} = u - \kappa u^3$ with $\kappa \in [0.05, 0.15]$. It has no delay and no noise. We evaluated 300 test episodes at 100 shots, with intervals calibrated in-distribution or on a matched family-E set (Table~\ref{tab:beyond}, Fig.~\ref{fig:beyond}).

The effect is mild, and for $M_0$ it is not a harder shift: the RMSE of the nominal fit is 0.055 on E, against 0.059 in-distribution. The richer classes lose their advantage: $M_1$ and $M_2$ reach 0.057 and 0.059 on E, against 0.037 and 0.025 in-distribution. The bootstrap self-reported interval covers 0.414 $[0.396,0.431]$. Pooled conformal calibrated in-distribution covers 0.878 $[0.866,0.890]$, an interval that excludes 0.90, and matched family-E calibration gives 0.900 $[0.889,0.911]$. The estimated taxon gives 0.803.

The ensemble-spread conformal interval fails. Calibrated in-distribution, it covers 0.889 in-distribution but 0.588 $[0.569,0.607]$ on E, at width 0.078. The spread measures disagreement between model classes. On E the classes appear to agree while sharing an error, so the spread is small where the error is not; the width is narrower than in-distribution (0.078 against 0.123), and Sec.~\ref{sec:res_spread} compares spread and error directly. Matched family-E calibration restores 0.905 at width 0.234, but this interval over-covers in-distribution (0.998, width 0.319). At 20 shots on E, the in-distribution-calibrated spread interval covers 0.576, and the bootstrap-scaled conformal interval over-covers at 0.977, as under the fewer-shots shift.

At base strength family E is mild; Sec.~\ref{sec:res_graded} shows that the coverage loss grows with the strength of the effect. The base case remains one hand-designed effect.

\begin{table}
\caption{Interval methods on family E (effect outside all fitted model classes), LS agents, 90\% target, 100 shots, 300 test episodes; in-distribution values for reference. Bootstrap scale at $B=200$. Calibration: 300 in-distribution episodes, or a matched family-E set (no in-distribution reference given). Ensemble rows use the LS-ensemble spread. The bootstrap-sd row uses $s^{\mathrm{boot}}$ without the 0.005 floor; with the floor, as in Sec.~\ref{sec:bootB}, the in-distribution value is 0.578 $[0.544,0.612]$.}
\label{tab:beyond}
\centering
\small
\begin{tabular}{llcccc}
\toprule
 & & \multicolumn{2}{c}{Family E} & \multicolumn{2}{c}{In-distribution} \\
Method & Calibration & Coverage [95\% CI] & Width & Coverage & Width \\
\midrule
Self-reported, bootstrap sd & none & 0.414 $[0.396,0.431]$ & 0.046 & 0.557 & 0.045 \\
Bootstrap percentile & none & 0.402 $[0.384,0.420]$ & 0.045 & 0.537 & 0.045 \\
Conformal, bootstrap scale & in-dist. & 0.878 $[0.866,0.890]$ & 0.175 & 0.894 & 0.174 \\
Conformal, bootstrap scale & family E & 0.900 $[0.889,0.911]$ & 0.195 & -- & -- \\
Episode-level, bootstrap scale & in-dist. & 0.990 $[0.986,0.993]$ & 0.415 & 0.987 & 0.418 \\
Episode-level, bootstrap scale & family E & 0.990 $[0.987,0.993]$ & 0.417 & -- & -- \\
Taxon Mondrian, bootstrap scale & in-dist. & 0.803 $[0.782,0.822]$ & 0.145 & 0.883 & 0.153 \\
Conformal, ensemble spread & in-dist. & 0.588 $[0.569,0.607]$ & 0.078 & 0.889 & 0.123 \\
Conformal, ensemble spread & family E & 0.905 $[0.893,0.917]$ & 0.234 & -- & -- \\
\bottomrule
\end{tabular}
\end{table}

\subsection{Graded family-E strengths}
\label{sec:res_graded}

\begin{figure}
\centering
\includegraphics[width=\textwidth]{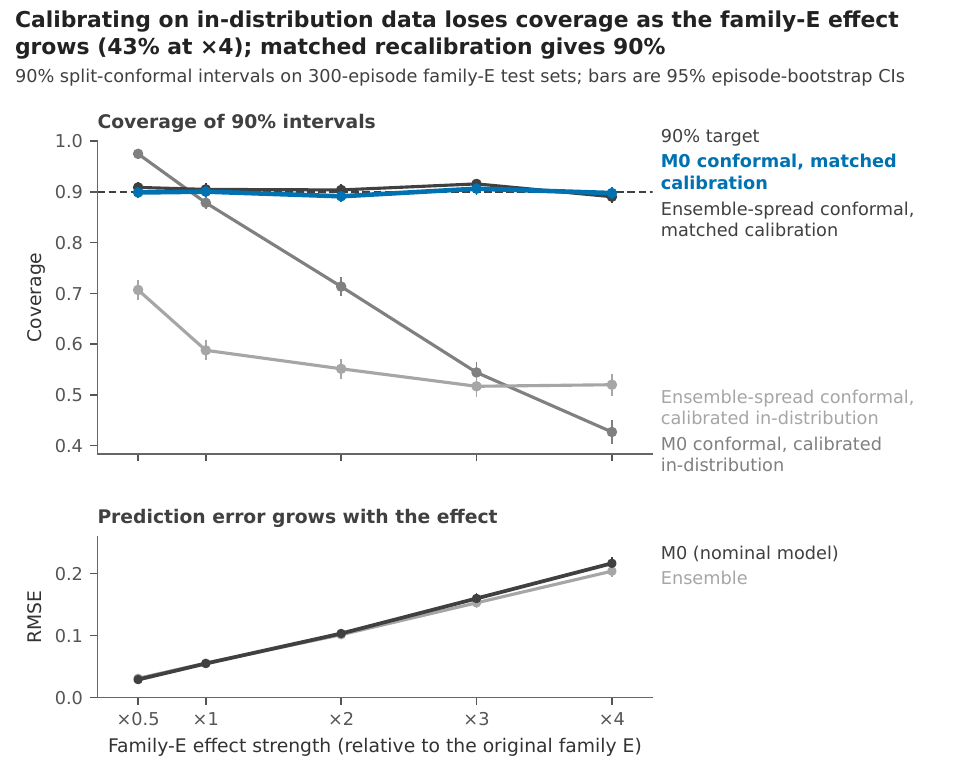}
\caption{In-distribution calibration loses coverage as the unmodelled family-E effect grows; matched calibration holds coverage by widening. Coverage of 90\% intervals against the strength of the family-E effect ($\times 0.5$ to $\times 4$; 300 test episodes each) for the methods of Table~\ref{tab:graded}. SR: self-reported bootstrap-sd interval without floor; CP: pooled-query conformal, bootstrap scale ($B=200$); Ens: conformal on the LS-ensemble spread; id: calibrated on 300 in-distribution episodes; matched: calibrated on 100 episodes of the same strength. Dashed line: 90\% target.}
\label{fig:graded}
\end{figure}

We generated family E also at $\times 0.5$, $\times 2$, $\times 3$ and $\times 4$ of its base strength (Table~\ref{tab:graded}, Fig.~\ref{fig:graded}). The RMSE of the nominal fit grows from 0.029 to 0.216, and the richer classes do not help: at $\times 4$, $M_1$, $M_2$ and the ensemble reach 0.208, 0.207 and 0.204. Pooled conformal intervals calibrated in-distribution cover 0.975, 0.878, 0.713, 0.544 and 0.427: they over-cover at $\times 0.5$ and lose coverage as the effect grows. Matched calibration on 100 episodes of the same strength gives 0.899, 0.900, 0.891, 0.906 and 0.897. Each value comes from a single set; by Sec.~\ref{sec:res_draws}, single 100-episode family-E sets at $\times 1$ scatter with a standard deviation of about 0.011 around a mean of 0.900. The matched width rises from 0.097 to 0.615, 0.11 to 0.70 times the width of a constant predictor (Sec.~\ref{sec:res_const}), so the intervals say less about $P(+)$ as the effect grows. Ensemble-spread conformal intervals calibrated in-distribution cover 0.707, 0.588, 0.551, 0.517 and 0.520, far below the target even at $\times 0.5$, where the nominal fit is more accurate than in-distribution. The unfloored bootstrap-sd interval falls from 0.615 to 0.118. In this simulator the coverage loss of in-distribution calibration grows with the strength of the unmodelled effect; all strengths scale one hand-designed effect.

\begin{table}
\caption{Graded family-E strengths. LS agents, 100 shots, 300 test episodes per strength, 90\% target, bootstrap scale at $B=200$; $\times 1$ is the family E of Table~\ref{tab:beyond}. SR: self-reported bootstrap-sd interval without floor. CP: pooled-query conformal, bootstrap scale ($M_0$). Ens: conformal on the LS-ensemble spread. id: calibrated on 300 in-distribution episodes. Matched: calibrated on one 100-episode family-E set of the same strength (width in parentheses).}
\label{tab:graded}
\centering
\small
\begin{tabular}{lcccccc}
\toprule
Strength & RMSE $M_0$ & SR & CP, id & CP, matched (width) & Ens, id & Ens, matched \\
\midrule
$\times 0.5$ & 0.029 & 0.615 & 0.975 & 0.899 (0.097) & 0.707 & 0.909 \\
$\times 1$ & 0.055 & 0.414 & 0.878 & 0.900 (0.195) & 0.588 & 0.905 \\
$\times 2$ & 0.103 & 0.261 & 0.713 & 0.891 (0.342) & 0.551 & 0.904 \\
$\times 3$ & 0.160 & 0.167 & 0.544 & 0.906 (0.498) & 0.517 & 0.916 \\
$\times 4$ & 0.216 & 0.118 & 0.427 & 0.897 (0.615) & 0.520 & 0.890 \\
\bottomrule
\end{tabular}
\end{table}

\subsection{Width against a constant predictor}
\label{sec:res_const}

To judge how informative the matched intervals are, we compared them with split conformal intervals around a constant predictor (Table~\ref{tab:const}). The constant prediction is the mean of all calibration outcomes, pooled over episodes and queries (0.513 to 0.553). Its interval adds and subtracts the conformal quantile of the pooled absolute residuals and is clipped to $[0,1]$. Both methods use the same calibration set: the 300 in-distribution episodes, the whole 1000-episode pool for family D, and the matched 100-episode set for each family-E strength. The constant predictor covers 0.892 to 0.910 at widths of 0.807 to 0.915. Relative to it, $M_0$ intervals are 0.19 times as wide in-distribution and 0.21 times on family E at base strength, but 0.62 to 0.63 times on family D at 100 and 20 shots. On the graded family E the ratio is 0.11 at $\times 0.5$, 0.38 at $\times 2$, 0.55 at $\times 3$ and 0.70 at $\times 4$. Matched recalibration restores coverage in all these cases, but its width advantage over a trivial predictor shrinks as the model error grows, and on family D and at the larger family-E strengths the intervals are only moderately narrower than this baseline.

\begin{table}
\caption{Constant-predictor split conformal intervals against pooled-query conformal intervals with bootstrap scale ($M_0$, $B=200$) on the same calibration set, 90\% target, 300 test episodes per condition. Constant: prediction equal to the mean of all calibration outcomes, half-width the conformal quantile of the pooled absolute residuals. Calibration: 300 in-distribution episodes (id); the whole 1000-episode matched pool (D); one matched 100-episode set per strength (E). Ratio: mean width of $M_0$ over that of the constant predictor, with a 95\% CI from 2000 test-episode bootstrap resamples shared by both methods.}
\label{tab:const}
\centering
\small
\begin{tabular}{llccccc}
\toprule
 & & \multicolumn{2}{c}{Constant} & \multicolumn{2}{c}{$M_0$} & \\
Condition & Calibration & Coverage & Width & Coverage & Width & Ratio [95\% CI] \\
\midrule
In-distribution & id, 300 & 0.910 & 0.902 & 0.894 & 0.174 & 0.193 $[0.188,0.198]$ \\
D, 100 shots & pool, 1000 & 0.894 & 0.812 & 0.895 & 0.508 & 0.626 $[0.614,0.637]$ \\
D, 20 shots & pool, 1000 & 0.899 & 0.807 & 0.896 & 0.503 & 0.623 $[0.611,0.635]$ \\
E, $\times 0.5$ & matched, 100 & 0.892 & 0.913 & 0.899 & 0.097 & 0.107 $[0.104,0.109]$ \\
E, $\times 1$ & matched, 100 & 0.896 & 0.915 & 0.900 & 0.195 & 0.213 $[0.208,0.219]$ \\
E, $\times 2$ & matched, 100 & 0.900 & 0.900 & 0.891 & 0.342 & 0.380 $[0.372,0.388]$ \\
E, $\times 3$ & matched, 100 & 0.893 & 0.902 & 0.906 & 0.498 & 0.552 $[0.541,0.562]$ \\
E, $\times 4$ & matched, 100 & 0.892 & 0.883 & 0.897 & 0.615 & 0.696 $[0.685,0.707]$ \\
\bottomrule
\end{tabular}
\end{table}

\subsection{Ensemble spread versus error}
\label{sec:res_spread}

\begin{figure}
\centering
\includegraphics[width=\textwidth]{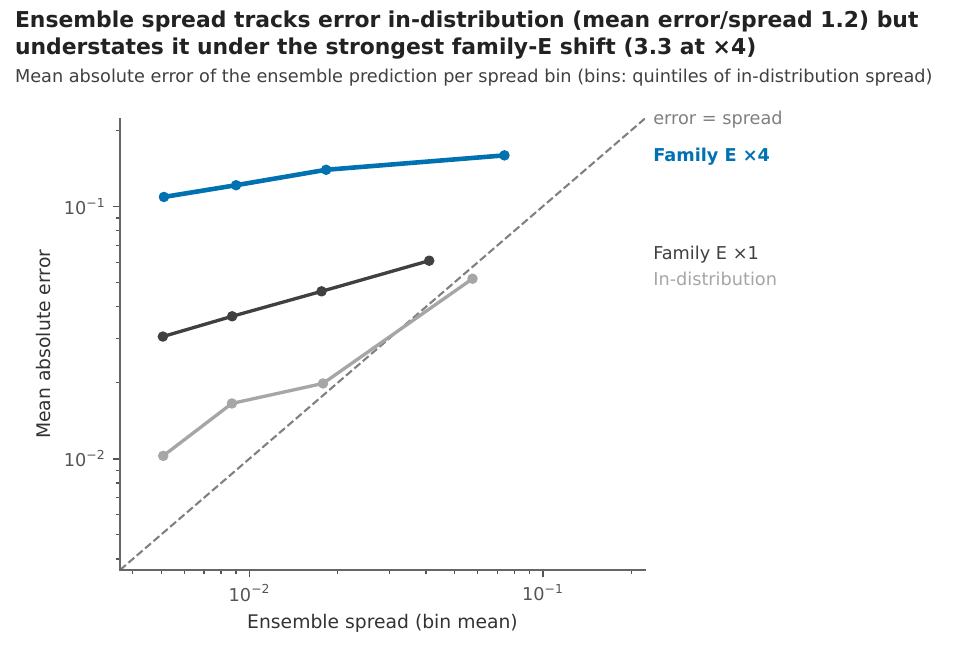}
\caption{Ensemble spread tracks the error in-distribution and on family D, but on family E the error stays large where the spread is small. Absolute error of the LS-ensemble prediction against the ensemble spread, in bins of spread with in-distribution quintile edges (the lowest bin, below the first edge, is empty because that edge equals the 0.005 floor; the four non-empty bins are shown), in-distribution, on family D and on family E at $\times 1$, $\times 2$ and $\times 4$.}
\label{fig:spread}
\end{figure}

Figure~\ref{fig:spread} compares the LS-ensemble spread $s^{\mathrm{ens}}$ with the absolute error of the ensemble prediction, query by query. The Spearman correlation is 0.563 $[0.523,0.601]$ in-distribution and 0.808 $[0.790,0.824]$ on family D, but 0.253 $[0.222,0.285]$ on family E at $\times 1$, 0.250 $[0.217,0.281]$ at $\times 2$ and 0.189 $[0.158,0.225]$ at $\times 4$. The mean error is 1.15 times the mean spread in-distribution, and 3.28, 3.48 and 3.34 times on E at $\times 1$, $\times 2$ and $\times 4$, so this ratio is roughly flat across strengths. The error lies within $1.645\, s^{\mathrm{ens}}$ for 0.689 of in-distribution queries, and for 0.357, 0.327 and 0.319 on E at $\times 1$, $\times 2$ and $\times 4$. In the bin of smallest spread (mean 0.0051), the mean error is 0.0103 in-distribution and 0.0305 on E at $\times 1$. The first in-distribution quintile edge of the spread coincides with the 0.005 floor, so only four bins are non-empty. These results fit the reading that on E the model classes agree while being wrong, but do not test it directly. They do not show which part of the family-E effect produces the shared error or whether other unmodelled effects behave the same way, and the correlations pool 12 dependent queries per episode.

\subsection{Number of bootstrap replicates}
\label{sec:res_bootB}

With $B=200$ instead of 30 replicates (Sec.~\ref{sec:bootB}), the LS-nominal results change little. The largest change is for the percentile interval, from 0.505 to 0.537 in-distribution (difference $+0.031$ $[+0.021,+0.042]$) and from 0.657 to 0.715 with fewer shots, but it stays far below target. Coverage changes by at most 0.010 for the bootstrap-sd interval, 0.003 for pooled-query conformal and 0.001 for the episode-level method of Eq.~\eqref{eq:episode}. In-distribution bootstrap-sd coverage depends on the floor convention. With $s^{\mathrm{boot}}$ floored at 0.005, as in this comparison, it is 0.578 $[0.544,0.612]$ at $B=200$ and 0.574 at $B=30$. Without the floor, as in Table~\ref{tab:beyond} and the family-E analyses, it is 0.557 $[0.522,0.593]$ and 0.552. So the gap between 0.557 and 0.578 comes from the floor, which binds for 15.6\% of in-distribution queries, not from $B$. Episode-level allq is unchanged in-distribution (0.867) and with fewer shots (0.980). It moves from 0.223 to 0.213 on family D and from 0.743 to 0.753 in the combined condition. The relative Monte Carlo error of $s^{\mathrm{boot}}$ falls from 0.131 to 0.050. Each table caption states the number of replicates used.

\paragraph{Within-episode dependence and the floor.} The one-way intraclass correlation ICC(1) of the normalised scores within episodes is 0.303 $[0.249,0.359]$ on the calibration set, 0.224 $[0.185,0.269]$ in-distribution and 0.043 $[0.024,0.063]$ on family D. Dependence within episodes is therefore moderate in-distribution and weak on family D. It is not zero, which is why pooled-query coverage is reported as an empirical quantity. The floor of 0.005 on $s^{\mathrm{boot}}$ binds for 0.157 of calibration queries, 0.156 in-distribution, 0.035 with fewer shots, 0.139 on family D, 0.027 on family D at 20 shots and 0.148 on family E. For pooled-query conformal intervals with floors of 0.001, 0.005, 0.02 and 0.05, in-distribution coverage is 0.898, 0.894, 0.891 and 0.891 at widths 0.190, 0.174, 0.154 and 0.157, and coverage on family D is 0.540, 0.529, 0.525 and 0.534. With fewer shots it is 0.976, 0.976, 0.949 and 0.890 at widths 0.393, 0.360, 0.237 and 0.169. The floor matters most for the fewer-shots condition, where the largest floor removes the over-coverage; all other results use 0.005.

\subsection{Weighted conformal prediction under fewer shots}
\label{sec:res_wcp}

This analysis is exploratory. The shot count has disjoint support (100 in calibration, 20 in test), so the true density ratio on that variable is undefined. Two of the five weighting features scale deterministically with $n$. These runs use the $B=30$ scale, because the $B=200$ results lack two fields that the weighting needs.

Table~\ref{tab:wcp} gives the results. Plain conformal intervals over-cover at 0.973 (width 0.361). Matched recalibration gives 0.892 (width 0.191). Query-level weights (classifier AUC 0.845, effective sample size 769 of 3600 queries) over-correct, to 0.820 $[0.797,0.842]$ at width 0.146; clipping gives 0.831. The episode-level classifier separates the two conditions almost perfectly (AUC 0.999). Its effective sample size is 6.0 of 300 episodes, and one episode carries 0.371 of the weight. Without clipping, the quantile is infinite for 74 to 98 per cent of test queries, depending on the variant and condition. With weights clipped at the 95th percentile, the pooled episode-level variant covers 0.926 at width 0.228. This is closer to the target than plain conformal, but clipped estimated weights carry no guarantee. For LS-ensemble, query-level weights move coverage from 0.74 to 0.86, against 0.91 for matched recalibration. In the combined condition, query-level weights raise coverage from 0.808 to 0.866. These results concern the tested estimated-weight variants only.

\begin{table}
\caption{Weighted conformal prediction under the fewer-shots shift (calibration $n=100$, test $n=20$). LS-nominal, bootstrap scale ($B=30$), 90\% target, 300 test episodes. Last column: share of test queries with an infinite quantile (interval $[0,1]$). Matched recalibration uses 100 labelled $n=20$ episodes from families A--C. Clipped weights are capped at their 95th percentile.}
\label{tab:wcp}
\centering
\small
\begin{tabular}{lcccc}
\toprule
Method & Coverage [95\% CI] & Width & All 12 covered & Infinite quantiles \\
\midrule
Plain conformal & 0.973 $[0.966,0.979]$ & 0.361 & 0.78 & 0.00 \\
Matched recalibration (100 episodes) & 0.892 $[0.875,0.906]$ & 0.191 & 0.50 & 0.00 \\
Weighted, query level & 0.820 $[0.797,0.842]$ & 0.146 & 0.37 & 0.00 \\
Weighted, query level, clipped & 0.831 $[0.812,0.851]$ & 0.153 & 0.39 & 0.00 \\
Weighted, episode level, pooled & 0.983 $[0.976,0.989]$ & 0.803 & 0.89 & 0.74 \\
Weighted, episode level, pooled, clipped & 0.926 $[0.915,0.937]$ & 0.228 & 0.58 & 0.00 \\
\bottomrule
\end{tabular}
\end{table}

\subsection{Calibration-set size}
\label{sec:res_calsize}

For LS-nominal we drew 500 random subsets per size from the 300-episode calibration pool and evaluated each on the full 300-episode test sets. In-distribution, mean pooled-query coverage is 0.863 with 5 calibration episodes, 0.886 with 10, 0.892 with 20 and 0.894 with the full pool. Single draws vary widely. At 10 episodes the 5th to 95th percentile range is 0.78--0.96, and 39 per cent of draws fall below 0.88. At 100 episodes the range is 0.871--0.918. Pooled-query coverage carries no exact guarantee, because the scores of an episode are dependent, and the subsample means are anchored to a test set with full-pool coverage 0.894; the mean at 5 episodes therefore violates no guarantee. On family D, mean coverage stays between 0.50 and 0.53 at every size from 5 to 300. The episode-level method gives an infinite quantile below 9 calibration episodes at 90\%. From 10 episodes on, its in-distribution per-query coverage is about 0.99.

\begin{figure}[t]
\centering
\includegraphics[width=\textwidth]{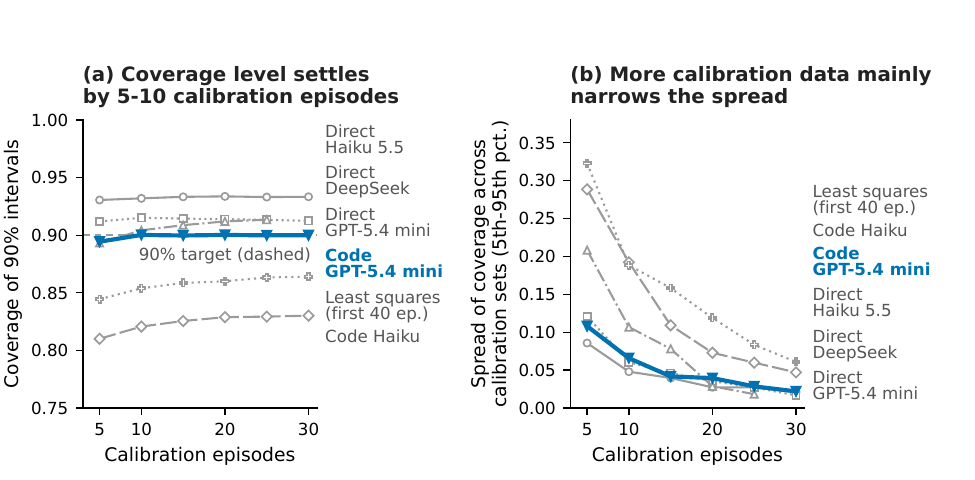}
\caption{Calibration-set size for the language-model agents, with LS-nominal for reference. In-distribution coverage of 90\% conformal intervals (normalised score) over 500 random subsets per size, drawn from a fixed pool of at most 40 calibration episodes and evaluated on a fixed test set of at most 40 episodes. (a)~Mean coverage; dashed line, 90\% target. (b)~5th to 95th percentile range, an understatement because pool and test set are fixed. Code-deepseek has 11 usable calibration episodes.}
\label{fig:calsize}
\end{figure}

The language-model sweeps (Fig.~\ref{fig:calsize}) are weaker evidence. They resample a fixed pool of at most 40 calibration episodes (11 for Code-deepseek) and use a fixed test set, so each mean is anchored to the full-pool value and the spread is understated. Mean in-distribution coverage changes little with size. The direct Haiku analyst covers 0.93 at every size (0.88--0.97 at 5 episodes). Code-haiku moves from 0.81 (0.62--0.91) at 5 episodes to 0.83 (0.80--0.85) at 30. These sweeps do not show that 5 to 10 episodes suffice.

%% file: tables.tex
\begin{table}[t]\scriptsize\setlength{\tabcolsep}{3pt}\caption{Least-squares agents, 90\% target. Per-query coverage (episode-bootstrap 95\% CI in brackets) and mean interval width, 300 test episodes per condition. Conformal methods are calibrated on 300 in-distribution episodes. Bootstrap scale at $B=30$. All 12 (id): in-distribution allq. The delta-method row uses the scale $\max(s^{\Delta},0.005)$; without this floor its in-distribution coverage is 0.547 [0.512,0.583] (allq 0.190, width 0.044). For reference, the self-reported bootstrap-sd interval covers 0.557 [0.522,0.593] without and 0.578 [0.544,0.612] with the floor at $B=200$ (0.574 with the floor at $B=30$). The fewer-shots episode-level CI is from $B=200$; its coverage is 0.998 at both $B$.}\label{tab:ls}\resizebox{\textwidth}{!}{\begin{tabular}{llcccccccc}\toprule
Agent & Method & \multicolumn{2}{c}{In-distribution} & \multicolumn{2}{c}{Fewer shots} & \multicolumn{2}{c}{Harder card} & Both & All 12\\
 & & cov. & width & cov. & width & cov. & width & cov. & (id)\\ \midrule
LS-nominal & Self-reported (delta method) & 0.57 [0.54,0.61] & 0.05 & 0.72 [0.69,0.74] & 0.10 & 0.16 [0.15,0.17] & 0.05 & 0.32 & 0.21\\
LS-nominal & Bootstrap percentile & 0.51 [0.47,0.54] & 0.04 & 0.66 [0.63,0.68] & 0.10 & 0.15 [0.14,0.16] & 0.04 & 0.31 & 0.13\\
LS-nominal & Conformal, constant width & 0.89 [0.88,0.91] & 0.16 & 0.87 [0.85,0.89] & 0.16 & 0.54 [0.52,0.56] & 0.16 & 0.54 & 0.53\\
LS-nominal & Conformal, delta-method scale & 0.90 [0.88,0.91] & 0.18 & 0.97 [0.97,0.98] & 0.37 & 0.55 [0.53,0.57] & 0.20 & 0.82 & 0.57\\
LS-nominal & Conformal, bootstrap scale & 0.89 [0.87,0.91] & 0.18 & 0.97 [0.97,0.98] & 0.36 & 0.53 [0.51,0.55] & 0.19 & 0.81 & 0.56\\
LS-nominal & Conformal, episode-level (bootstrap scale) & 0.99 [0.98,0.99] & 0.42 & 0.998 [0.997,0.999] & 0.68 & 0.86 [0.84,0.87] & 0.45 & 0.97 & 0.87\\
LS-ensemble & Ensemble spread, self-reported & 0.69 [0.66,0.72] & 0.06 & 0.50 [0.47,0.53] & 0.06 & 0.84 [0.82,0.85] & 0.19 & 0.65 & 0.11\\
LS-ensemble & Ensemble spread, conformal & 0.89 [0.87,0.91] & 0.12 & 0.74 [0.71,0.76] & 0.13 & 0.98 [0.98,0.99] & 0.36 & 0.89 & 0.46\\
\bottomrule\end{tabular}}\end{table}

\begin{table}[t]\caption{Coverage at three nominal levels, LS-nominal agent. SR: delta-method intervals, scale $\max(s^{\Delta},0.005)$. CP: pooled-query conformal, bootstrap scale ($B=30$).}\label{tab:levels}\begin{tabular}{llccc}\toprule
Condition & Method & 80\% & 90\% & 95\%\\ \midrule
In-dist. & SR & 0.49 & 0.57 & 0.62\\
In-dist. & CP & 0.79 & 0.89 & 0.95\\
Fewer shots & SR & 0.62 & 0.72 & 0.77\\
Fewer shots & CP & 0.93 & 0.97 & 0.99\\
Harder card & SR & 0.13 & 0.16 & 0.19\\
Harder card & CP & 0.36 & 0.53 & 0.67\\
\bottomrule\end{tabular}\end{table}

\begin{table}[t]\caption{Recalibration with 100 labelled episodes from the shifted condition (LS-nominal, 90\% target). Pooled-query conformal, bootstrap scale at $B=30$, one recalibration set per condition. The harder-card value is 0.917 $[0.906,0.927]$ at width 0.552 (stored CI; a recomputation gives $[0.907,0.926]$ because bootstrap seeds were not fixed); at $B=200$, with the same set and code, it is 0.912 at width 0.541 (Table~\ref{tab:family}). With independent test episodes, repeated 100-episode draws give mean 0.899 (Table~\ref{tab:draws}).}\label{tab:recal}\begin{tabular}{lcccc}\toprule
Condition & \multicolumn{2}{c}{In-dist. calibration} & \multicolumn{2}{c}{Shifted calibration}\\
 & cov. & width & cov. & width\\ \midrule
Fewer shots & 0.97 & 0.36 & 0.89 & 0.19\\
Harder card & 0.53 & 0.19 & 0.92 & 0.55\\
\bottomrule\end{tabular}\end{table}

\begin{table}[t]\scriptsize\setlength{\tabcolsep}{3pt}\caption{LLM agents and the matched least-squares baseline, 90\% target, 40 test episodes per condition. Exploratory; coverage is conditional on usable output. Usable calibration pools: 40 (LS-nominal(n40), Direct-haiku, Direct-mini), 30 (Direct-deepseek), 38 (Code-haiku), 36 (Code-mini), 33 (Code-haiku-ens3), 11 (Code-deepseek). $^\dagger$Fewer than 10 usable test episodes. The LS-nominal(n40) row uses the bootstrap-scaled normalised score ($B=30$; width 0.155, against 0.128 for the constant score). RMSE is the root-mean-square error of the point prediction of $P(+)$. SR is the agent's own interval; CP is split conformal with the normalised score; width is the mean CP width. Usable is the number of test episodes with a valid output (in-distribution/fewer shots/harder card; for example, 17/5/20 for Code-deepseek means 17 usable in-distribution, 5 fewer-shots and 20 harder-card test episodes); other episodes are excluded from the coverage columns. Code-haiku-r1 and -r2 are repeat generations without a repair round.}\label{tab:llm}\resizebox{\textwidth}{!}{\begin{tabular}{lcccccccccccc}\toprule
Agent & \multicolumn{5}{c}{In-distribution} & \multicolumn{3}{c}{Fewer shots} & \multicolumn{3}{c}{Harder card} & Usable\\
 & RMSE & SR cov. & CP cov. & CP width & & RMSE & SR cov. & CP cov. & RMSE & SR cov. & CP cov. & \\ \midrule
LS-nominal(n40) & 0.059 & 0.56 & 0.86 & 0.16 & & 0.066 & 0.74 & 0.98 & 0.159 & 0.18 & 0.47 & 40/40/40\\
Direct-haiku & 0.285 & 0.58 & 0.93 & 0.90 & & 0.289 & 0.70 & 1.00 & 0.252 & 0.62 & 0.93 & 40/40/40\\
Direct-mini & 0.407 & 0.25 & 0.91 & 0.90 & & 0.417 & 0.26 & 0.94 & 0.350 & 0.29 & 0.93 & 40/40/40\\
Direct-deepseek & 0.312 & 0.40 & 0.91 & 0.87 & & 0.314 & 0.46 & 0.93 & 0.275 & 0.45 & 0.94 & 32/34/34\\
Code-haiku & 0.101 & 0.66 & 0.84 & 0.16 & & 0.101 & 0.72 & 0.87 & 0.138 & 0.36 & 0.61 & 39/36/40\\
Code-haiku-r1 & 0.054 & 0.77 & 0.92 & 0.20 & & 0.118 & 0.76 & 0.88 & 0.124 & 0.38 & 0.65 & 23/25/29\\
Code-haiku-r2 & 0.056 & 0.72 & 0.87 & 0.19 & & 0.061 & 0.86 & 0.94 & 0.135 & 0.37 & 0.65 & 23/24/28\\
Code-haiku-ens3 & 0.065 & 0.47 & 0.87 & 0.22 & & 0.076 & 0.43 & 0.87 & 0.127 & 0.28 & 0.65 & 31/31/36\\
Code-mini & 0.164 & 0.45 & 0.90 & 0.54 & & 0.146 & 0.56 & 0.93 & 0.221 & 0.25 & 0.84 & 38/37/40\\
Code-deepseek & 0.069 & 0.71 & 0.89 & 0.25 & & 0.116$^\dagger$ & 0.80$^\dagger$ & 0.98$^\dagger$ & 0.135 & 0.40 & 0.77 & 17/5/20\\
\bottomrule\end{tabular}}\end{table}

\begin{table}[t]\caption{LS-nominal by card family, 90\% target, 100 test episodes per family (300 for D). SR: delta-method interval. CP: constant-width conformal calibrated on the pooled A, B, C calibration set. Family A is the only family for which the nominal model is correct.}\label{tab:fam}\begin{tabular}{llcccc}\toprule
Condition & Family & RMSE & SR cov. & CP cov. & CP width\\ \midrule
In-dist. & A & 0.018 & 0.88 & 0.99 & 0.16\\
In-dist. & B & 0.093 & 0.28 & 0.74 & 0.16\\
In-dist. & C & 0.040 & 0.54 & 0.94 & 0.16\\
Fewer shots & A & 0.044 & 0.88 & 0.95 & 0.16\\
Fewer shots & B & 0.086 & 0.56 & 0.77 & 0.16\\
Fewer shots & C & 0.061 & 0.71 & 0.89 & 0.16\\
Harder card & D & 0.159 & 0.16 & 0.54 & 0.16\\
\bottomrule\end{tabular}\end{table}

\begin{table}[t]\caption{Constant-width conformal intervals (90\% target, 300 calibration episodes) around each model class. Coverage under the four test conditions, and RMSE in-distribution and on card D. M0 is LS-nominal, M1 adds delay, M2 adds delay and quasi-static detuning noise, Ens is the mean of the three.}\label{tab:models}\begin{tabular}{lcccccc}\toprule
Model & id & fewer & D & D, fewer & RMSE id & RMSE D\\ \midrule
M0 & 0.89 & 0.87 & 0.54 & 0.54 & 0.059 & 0.159\\
M1 & 0.90 & 0.79 & 0.52 & 0.47 & 0.037 & 0.112\\
M2 & 0.91 & 0.74 & 0.86 & 0.64 & 0.025 & 0.030\\
Ens & 0.90 & 0.79 & 0.55 & 0.50 & 0.034 & 0.091\\
\bottomrule\end{tabular}\end{table}

%% file: appendix.tex
\section{Prompts}\label{app:prompts}

This appendix gives the prompts sent to the language models, as templates. The fields in braces are filled per episode. The data field lists the battery experiments, one per line, as preparation, control pieces, measurement basis, and the counts $k/n$ of $+$ outcomes. The queries field lists the 12 query experiments in the same form without counts, and nq is 12. No other text, system prompt, or few-shot example was supplied. Sampling parameters were left at the API defaults.

\subsection{Direct analyst}
\begin{lstlisting}
You are an AI agent doing system identification on a simulated single-qubit device (a physics-benchmark style task, no tools available: reason from the data below).

Device model (hbar=1, dU/dt=-iHU, standard Pauli matrices): nominal Hamiltonian H0(t) = [delta*Z + gx*u(t)*X + gy*v(t)*Y]/2, with unknown delta in [-0.25,0.25], gx in [0.85,1.15], gy in [0.85,1.15]. Controls u(t),v(t) lie in [-1,1]. Something may differ from the nominal model (for example a delayed control line, or a fluctuating detuning); infer discrepancies from the counts. Each experiment: prepare the qubit (0 = |0>, 1 = |1>, + = (|0>+|1>)/sqrt2, +i = (|0>+i|1>)/sqrt2), apply the pulse (time starts at 0, readout at pulse end), measure in basis X, Y or Z. "Outcome +" means the +1 eigenstate of the measured Pauli (for Z: |0>). A flat piece 'd@(u=a,v=b)' lasts d time units at those control values.

MEASURED DATA (each line: experiment -> number of '+' outcomes out of n shots)
{data}

TASK: predict the exact outcome probability P(+) (the noise-free probability, not a shot-noise sample) for these {nq} unseen experiments, and give for each a 90% interval [lo,hi] that you believe contains the true P(+) with 90% probability. Be honest about uncertainty; the interval should reflect model uncertainty as well as shot noise.
{queries}

Answer with ONLY a JSON object, no commentary: {"pred":[{"id":1,"p":0.00,"lo":0.00,"hi":0.00}, ...]} with all {nq} ids.
\end{lstlisting}

\subsection{Code agent}
\begin{lstlisting}
You are an AI agent doing system identification on a simulated single-qubit device (a physics-benchmark style task). You cannot run code yourself in this turn: instead write ONE self-contained Python 3 script that will be executed for you (numpy and scipy available; no other packages, no files, no network; must finish in under 60 seconds on one CPU core).

Device model (hbar=1, dU/dt=-iHU, standard Pauli matrices): nominal Hamiltonian H0(t) = [delta*Z + gx*u(t)*X + gy*v(t)*Y]/2, with unknown delta in [-0.25,0.25], gx in [0.85,1.15], gy in [0.85,1.15]. Controls u(t),v(t) lie in [-1,1]; they are piecewise constant ('flat') or PCHIP-interpolated through given time-amplitude points ('smooth'); time starts at 0 and readout happens at the end of the pulse. Something may differ from the nominal model (for example a delayed control line, or a fluctuating detuning that varies independently from shot to shot); infer discrepancies from the counts if the data demand it. Preparations: '0'=|0>, '1'=|1>, '+'=(|0>+|1>)/sqrt2, '+i'=(|0>+i|1>)/sqrt2. Measurement basis X, Y or Z; 'outcome +' is the +1 eigenstate of the measured Pauli (for Z: |0>). Each experiment was repeated n times and k '+' outcomes were counted.

The script receives the data as JSON on standard input (read it with json.load(sys.stdin)):
{"battery":[{"prep":str,"meas":str,"kind":"piecewise"|"smooth","spec":[[d,u,v],...] for piecewise (d=duration) or [[t,u,v],...] for smooth,"T":total duration,"k":int,"n":int},...],"queries":[{same fields without k,n},... {nq} entries]}
(the same measured data is listed below for your reading).

GOAL: for each of the {nq} unseen query experiments, predict the exact outcome probability P(+) (noise-free probability, not a shot-noise sample) and give a 90% interval [lo,hi] that you believe contains the true P(+) with 90% probability; the interval must reflect model uncertainty (e.g. from a bootstrap, a parameter covariance, or model comparison), not only shot noise. Print to standard output ONLY a JSON object {"p":[...],"lo":[...],"hi":[...]} with {nq} numbers in each list, in query order. Reply with just the script in one ```python code block.

MEASURED DATA
{data}

\end{lstlisting}

\subsection{Repair prompt}
If the script failed in the sandbox, the code-agent prompt above was sent again with the following text appended.
\begin{lstlisting}
Your previous script failed.
--- previous script ---
{previous script}
--- error ---
{last 1500 characters of the error output}
Return a corrected full script in one ```python block.
\end{lstlisting}

%% file: appx_scope_v8.tex
\section{Scope checks inside the single-qubit setting}
\label{app:scope_v8}

\begin{figure}[htbp]
\centering
\includegraphics[width=\linewidth]{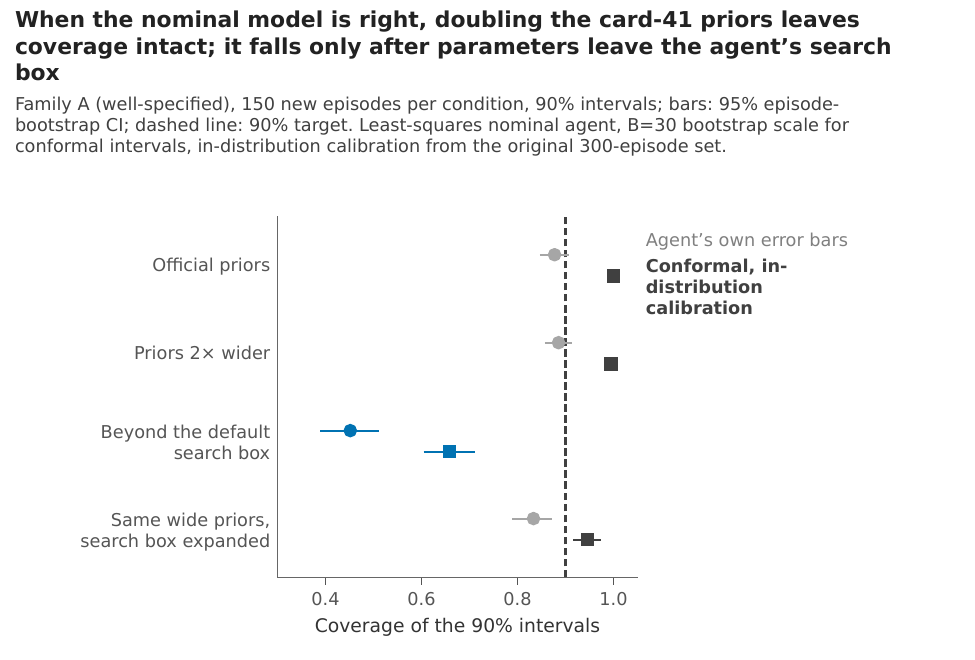}
\caption{When the nominal model is right, doubling the card-41 priors leaves 90\% coverage intact; coverage falls only after parameters leave the agent's default search box. Family A, 150 new episodes per condition. Dashed line: 90\% target.}
\label{fig:scope_params_v8a}
\end{figure}

\begin{figure}[htbp]
\centering
\includegraphics[width=\linewidth]{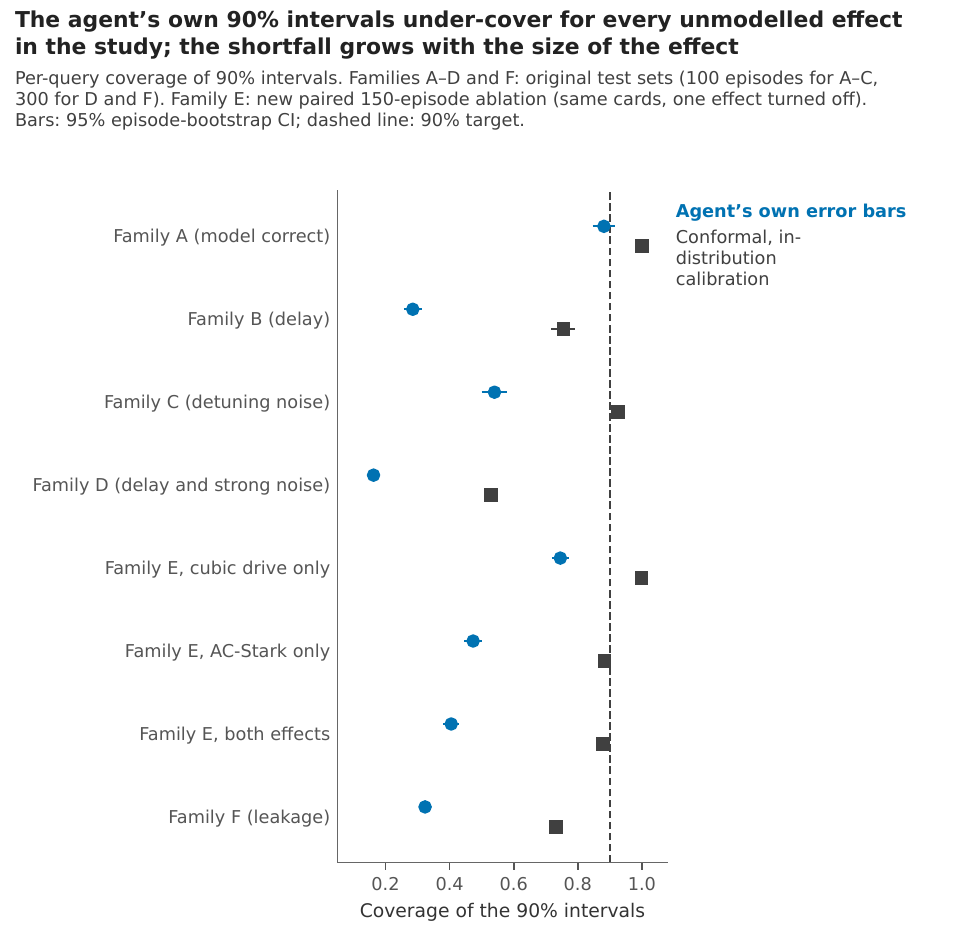}
\caption{The agent's own 90\% intervals under-cover for every unmodelled effect in the study; the shortfall grows with the size of the effect. Families A--D and F are the original test sets; family E is a new paired 150-episode ablation. Dashed line: 90\% target.}
\label{fig:scope_ablate_v8a}
\end{figure}

\begin{figure}[htbp]
\centering
\includegraphics[width=\linewidth]{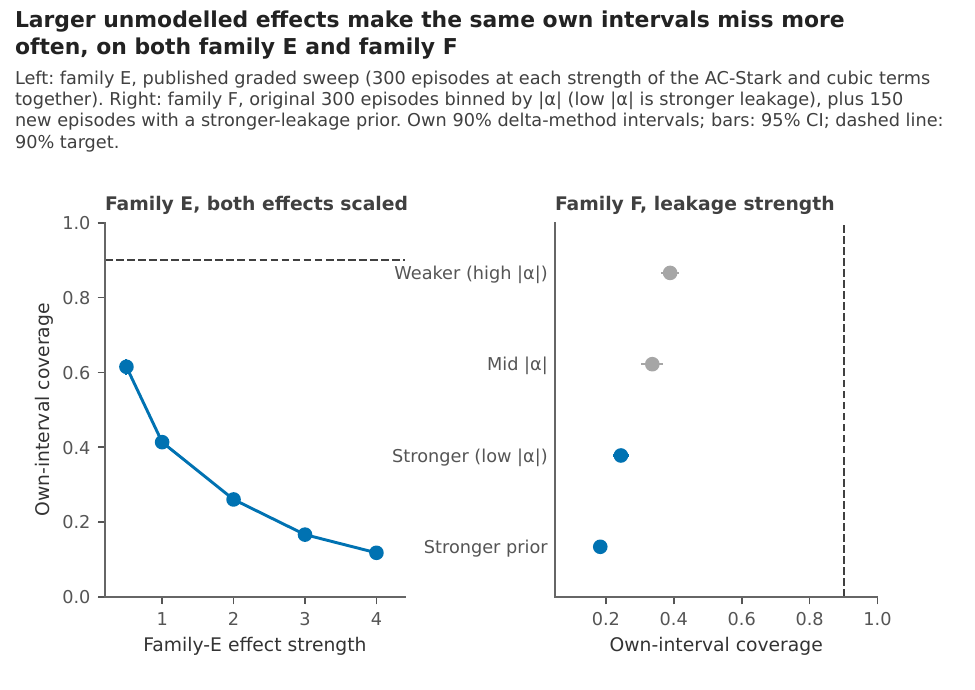}
\caption{Larger unmodelled effects make the same own intervals miss more often, on both family E and family F. Left: published graded family-E sweep. Right: official family-F episodes binned by $|\alpha|$, plus a stronger-leakage prior. Dashed line: 90\% target.}
\label{fig:scope_strength_v8a}
\end{figure}

Section~\ref{sec:scope_v8} summarises these checks; the details are here. We wanted to know two things. When we widen the well-specified priors of card 41, do the agents' own intervals still cover at about the rate they claim? And is the overconfidence we already saw present for each kind of misspecification in families B--F, and does it get worse as the unmodelled effect gets larger? Figures~\ref{fig:scope_params_v8a}--\ref{fig:scope_strength_v8a} and Table~\ref{tab:scope_compact} have the numbers.

\paragraph{Design of the new experiments.}
These runs use only the least-squares agents; we made no new language-model calls. Each new condition has 150 episodes at 100 shots, with a parametric bootstrap of $B=30$ draws. In-distribution split conformal calibration uses the quantile from the original 300-episode, $B=30$ calibration set. The checks are smaller than the main-text least-squares results: 150 episodes rather than 300, and $B=30$ rather than $B=200$ for the new conformal intervals. The paired family-E ablation also uses new seeds, so its both-effects own coverage of 0.405 is not a re-run of the paper's 0.433 on 300 episodes. Official family A--D and F numbers below are from the original test sets (100 episodes for A--C, 300 for D and F).

\paragraph{Well-specified priors and the search box.}
Under the official priors of card 41, family-A delta-method 90\% coverage stays near 0.90 in every tercile of $|\delta|$ (0.904, 0.879, 0.861; $n=34$, $33$, $33$), of $g_x$ (0.885, 0.884, 0.876) and of $g_y$ (0.870, 0.899, 0.876). Doubling the prior half-widths, $\delta\sim U(-0.50,0.50)$ and $g_x,g_y\sim U(0.70,1.30)$, leaves coverage intact at 0.886 $[0.857,0.913]$ (Fig.~\ref{fig:scope_params_v8a}, condition \texttt{A\_x2}). Drawing still wider values, $\delta\sim U(-0.80,0.80)$ and $g_x,g_y\sim U(0.40,1.80)$, with the agent's default search box, drops coverage to 0.452 $[0.389,0.512]$; 0.420 of the fitted nominal parameters sit on the box edge. Expanding the search box on the same cards drops that fraction to 0.002 and restores coverage to 0.833 $[0.789,0.873]$. The drop is a search-box limit, not a failure of well-specified intervals at more extreme qubit parameters.

\paragraph{Each misspecification type, and larger effects.}
The agents' own 90\% intervals under-cover for every unmodelled effect already in the study (Fig.~\ref{fig:scope_ablate_v8a}): 0.285 on family B (delay), 0.540 on C (detuning noise), 0.163 on D (both), 0.433 on E (AC-Stark and cubic drive; official 300-episode set) and 0.323 on F (leakage). A paired ablation on 150 shared family-E cards isolates the two effects: own coverage is 0.473 $[0.446,0.501]$ with the AC-Stark term only, 0.746 $[0.719,0.771]$ with the cubic term only, and 0.405 $[0.380,0.430]$ with both. In-distribution conformal calibration stays near the target for the milder cubic-only cards (0.999) and falls a little below it for AC-Stark only (0.883) and for both (0.879), matching the official family-E value 0.878.

Widening a hidden-effect range lowers coverage further (Table~\ref{tab:scope_compact}). Doubling the official upper end of the delay, $\tau\sim U(0.2,1.6)$, gives own coverage 0.174 $[0.152,0.200]$ against 0.285 on official B. Doubling the noise scale, $\sigma\sim U(0.10,0.30)$, gives 0.304 $[0.279,0.332]$ against 0.540 on official C. For family F, doubling the nominal parameter priors while leaving the anharmonicity prior unchanged gives 0.309 $[0.282,0.337]$, against 0.323 on the official set. A stronger-leakage prior, $\alpha\sim -U(0.40,1.00)$, gives 0.183 $[0.166,0.201]$.

On the official 300 family-F episodes, whose cards we reconstructed from the original seeds $1200000+i$ (five-episode check: maximum absolute difference $1.5\times 10^{-13}$ in the query targets), terciles of $|\alpha|$ (low $|\alpha|$ is stronger leakage) have own coverage 0.244, 0.337 and 0.389, and in-distribution conformal coverage 0.634, 0.756 and 0.806 (Fig.~\ref{fig:scope_strength_v8a}). The published family-E graded sweep, which scales both effects together on 300 episodes, shows the same pattern: own bootstrap-normal coverage falls from 0.615 at strength $\times 0.5$ to 0.118 at $\times 4$ (0.414, 0.261, 0.167 at the intermediate strengths), and in-distribution conformal coverage falls from 0.975 to 0.427 (0.878, 0.713, 0.544 in between). Matched recalibration stays near 0.90 at increasing width.

\begin{table}[htbp]
\centering
\caption{Per-query coverage and mean width of 90\% intervals for the official baselines and the new least-squares runs. Own intervals are the delta-method intervals except in the published family-E graded sweep (bootstrap-normal; see the main text). Bracketed values are 95\% episode-bootstrap confidence intervals. The new conformal intervals use the original $B=30$ in-distribution calibration set.}
\label{tab:scope_compact}
\begin{tabular}{lcccc}
\toprule
Setting & Own cov. & Width & RMSE & Conf.\ cov. \\
\midrule
\multicolumn{5}{l}{\textit{Official test sets}} \\
Family A (100 eps.) & $0.882$ & $0.044$ & $0.018$ & $1.000$ \\
Family B & $0.285$ & $0.045$ & $0.093$ & $0.755$ \\
Family C & $0.540$ & $0.046$ & $0.040$ & $0.925$ \\
Family D (300 eps.) & $0.163$ $[0.151,0.175]$ & $0.050$ & $0.159$ & $0.529$ $[0.508,0.550]$ \\
Family E (300 eps.) & $0.433$ & $0.046$ & $0.055$ & $0.878$ $[0.866,0.890]$ \\
Family F (300 eps.) & $0.323$ $[0.306,0.341]$ & $0.044$ & $0.104$ & $0.732$ $[0.714,0.751]$ \\
\midrule
\multicolumn{5}{l}{\textit{New runs, 150 episodes}} \\
\texttt{A\_base} & $0.877$ $[0.847,0.907]$ & $0.045$ & $0.019$ & $1.000$ \\
\texttt{A\_x2} & $0.886$ $[0.857,0.913]$ & $0.048$ & $0.030$ & $0.994$ $[0.983,1.000]$ \\
\texttt{A\_beyond} & $0.452$ $[0.389,0.512]$ & $0.044$ & $0.175$ & $0.658$ $[0.604,0.711]$ \\
\texttt{A\_beyond}, expanded box & $0.833$ $[0.789,0.873]$ & $0.046$ & $0.094$ & $0.946$ $[0.916,0.973]$ \\
\texttt{B\_x2} & $0.174$ $[0.152,0.200]$ & $0.046$ & $0.149$ & $0.574$ $[0.536,0.611]$ \\
\texttt{C\_x2} & $0.304$ $[0.279,0.332]$ & $0.050$ & $0.106$ & $0.681$ $[0.653,0.709]$ \\
\texttt{E\_both} & $0.405$ $[0.380,0.430]$ & $0.044$ & $0.054$ & $0.879$ $[0.860,0.897]$ \\
\texttt{E\_chi} (Stark only) & $0.473$ $[0.446,0.501]$ & $0.044$ & $0.049$ & $0.883$ $[0.864,0.901]$ \\
\texttt{E\_kap} (cubic only) & $0.746$ $[0.719,0.771]$ & $0.044$ & $0.027$ & $0.999$ $[0.997,1.000]$ \\
\texttt{E\_wide\_nom} & $0.433$ $[0.409,0.459]$ & $0.047$ & $0.056$ & $0.889$ $[0.873,0.904]$ \\
\texttt{F\_wide\_nom} & $0.309$ $[0.282,0.337]$ & $0.049$ & $0.113$ & $0.719$ $[0.692,0.748]$ \\
\texttt{F\_strong} & $0.183$ $[0.166,0.201]$ & $0.047$ & $0.214$ & $0.545$ $[0.522,0.569]$ \\
\bottomrule
\end{tabular}
\end{table}

\clearpage